\documentclass{article}
\usepackage[T1]{fontenc}
\usepackage[utf8]{inputenc}
\PassOptionsToPackage{numbers,sort&compress}{natbib}

\newif\ifAnonymousSubmission
\AnonymousSubmissionfalse
\ifAnonymousSubmission
  \usepackage[main]{neurips_2026}
\else
  \usepackage[preprint]{neurips_2026}
\fi

\newif\ifIncludeChecklist
\IncludeChecklistfalse

\input{cogwm-neurips.sty}

\newcommand{\ReportPaperTitle}{Cog-WM LHMM: Long-Horizon Mobile Manipulation with Explicit Memory and Predictive Supervision}

\newcommand{\ReportAuthors}{Scout Shan\textsuperscript{1,5,*}, Ding Li\textsuperscript{1,*}, Zhaoyang Lu\textsuperscript{1,2,*}, Lirui Liu\textsuperscript{1,4,*}, Shuo Zhang\textsuperscript{1,3,*},\\Leon Li\textsuperscript{1}, Lei Chen\textsuperscript{1}, Jack Yu\textsuperscript{1}, Senhua Zhu\textsuperscript{1}}
\newcommand{\ReportAuthorsPDF}{Scout Shan, Ding Li, Zhaoyang Lu, Lirui Liu, Shuo Zhang, Leon Li, Lei Chen, Jack Yu, Senhua Zhu}
\newcommand{\ReportAuthorNote}{\textsuperscript{*}These authors contributed equally and share first authorship.}
\newcommand{\ReportAffiliation}{\textsuperscript{1}Lab for Brain-Inspired Embodied Intelligence, EBKernel Technologies Co., Ltd\\\textsuperscript{2}Northeastern University\\\textsuperscript{3}University of Chinese Academy of Sciences\\\textsuperscript{4}Carnegie Mellon University\\\textsuperscript{5}Tsinghua University}

\newif\ifShowContents
\ShowContentsfalse

\title{\ReportPaperTitle}
\newcommand{\NeurIPSAuthorBlock}{%
  \begin{minipage}[t]{.96\textwidth}
    \centering
    \setlength{\parskip}{0pt}
    {\bfseries\ReportAuthors\par}
    \vspace{0.4em}
    {\normalfont\small\ReportAffiliation\par}
    \vspace{0.3em}
    {\normalfont\footnotesize\ReportAuthorNote\par}
  \end{minipage}
}
\author{\NeurIPSAuthorBlock}

\begin{document}
\maketitle
\begin{abstract}
Long-horizon mobile manipulation requires coordination between learned action skills, task context, and feedback about physical outcomes. We present Cog-WM Long-Horizon Mobile Manipulation (LHMM), a framework connecting an XR1 executor to a language-model planner, observation and motion tools, and explicit memory interfaces. The memory design separates frozen task experience, observed episode conditions, and tentative planner notes, with budgeted reads and validity rules. We report two empirical series with distinct configurations. In archived RoboCasa365 target50 evaluations with 2,500 selected-valid episodes per configuration, one-epoch XR1 SFT reaches 65.00\% success and an earlier complete Harness deployment reaches 70.60\%. That deployment also adds planner computation, same-task experience, simulator-derived feedback, and motion tools, so the difference characterizes the complete configurations. In separate policy-only evaluations, Future-all supplies one-second-ahead teacher-feature supervision at existing visual-token positions during SFT, preserving the rollout input sequence. With 5,000 demonstrations, the reported success-rate changes are +1.12 and +4.32 percentage points in the pretrain and target scene splits; with the full Human300 corpus, they are +0.20 and -1.04 points. The reported differences are mixed across training scales. The current modular memory interfaces and a development-time recursive self-improvement (RSI) controller are documented as implemented extensions whose individual task-performance benefits remain unmeasured.
\end{abstract}

\section{Introduction}
\label{sec:intro}

Long-horizon mobile manipulation requires a robot to connect local actions to goals that span locations and changing physical conditions. Moving an object from a cabinet to a distant work surface, for example, involves navigation, identification, grasping, transport, and placement. Success at an early step does not guarantee that its supporting conditions will persist: a grasp may be lost during transport, motion may invalidate a geometric estimate, and occlusion may make completion uncertain. Reliable coordination therefore depends on maintaining task context and checking what remains true as execution proceeds. Making historical experience and current evidence usable over this extended process is a central problem for robots expected to carry out dependent household activities.

Vision-language-action (VLA) models provide a strong basis for language-conditioned execution. OpenVLA, $\pi_0$, GR00T N1, Gemini Robotics, and Xiaomi-Robotics-1 illustrate advances in transferable representations, action generation, and adaptation~\cite{kim2024openvla,black2024pi0,nvidia2025gr00t,gemini2025robotics,xiaomi2026robotics1}. An action-policy interface, however, does not by itself specify how a surrounding task-level controller should select tools, recover relevant experience, or determine when an earlier assumption needs to be checked again. These decisions depend on how context is organized and exposed as well as on the competence of the learned executor.

Grounded planning addresses part of this coordination problem. SayCan combines language-level task selection with skill-feasibility estimates, while Inner Monologue incorporates execution feedback into subsequent decisions~\cite{ahn2022saycan,huang2022inner}. Reflective and reusable experience can further inform later behavior, as illustrated by Reflexion and SenseNova-RoboRSI~\cite{shinn2023reflexion,sensenova2026embodied}. For experience-assisted execution, a remaining interface question in our setting is how to distinguish historical advice from current observations and unverified planner notes. A previous trajectory can suggest an approach, but its coordinates and outcome do not establish the present scene state. Loading complete histories can also consume substantial context without identifying applicable evidence. Effective use of experience thus requires bounded access, explicit sources, and update rules that preserve uncertainty when observations are missing or supporting conditions change.

We introduce Cog-WM Long-Horizon Mobile Manipulation (LHMM), abbreviated Cog-WM LHMM, to make these information boundaries explicit around an XR1 executor. Harness connects a language-model planner to learned skills, observation and motion tools, and a memory interface. A frozen task-resource catalog supplies historical guidance, while episode working state records observed conditions, recent tool events, and tentative notes. Budgeted reads determine how this experience reaches the planner. Within the episode, environment feedback updates observed conditions, while planner hypotheses follow a separate write path. Note-validity rules expose when earlier estimates require rechecking. A configured read-before-motion condition establishes access to available experience, while its applicability remains subject to current observations. These mechanisms make the context supplied at each planning boundary inspectable without adding structured-memory inputs to XR1.

The framework also examines offline predictive supervision through Future-all. A training-only predictor uses existing visual-token hidden states to match one-second-ahead spatial features from a frozen teacher. The predictor, teacher, and future-frame targets are absent at inference, preserving the action-policy input sequence and conditioning interface. Future-all changes executor parameters during supervised fine-tuning, whereas runtime memory supplies context to a planner operating with a fixed checkpoint. The cognitive-map and metacognitive views in \cref{app:reference_views} organize task relationships, completion evidence, and feedback-dependent tool choices as functional information roles; they do not imply a separately learned graph or neural executive. A development-time recursive self-improvement (RSI) controller is documented separately in \cref{app:rsi_protocol}, with no reported RSI performance gain.

We report two empirical series with separate configurations. In the archived RoboCasa365 target50 comparison~\cite{nasiriany2026robocasa365}, one-epoch XR1 reaches 65.00\% selected-valid success and an earlier complete Harness deployment reaches 70.60\%, with 2,500 selected-valid episodes per configuration. That 5.60-percentage-point difference characterizes complete configurations: the Harness deployment also adds planner computation, same-task experience, enhanced simulator observations, and motion tools. It does not isolate the effects of the current modular memory interface or RSI. In the independent policy-only Future-all series, training with 5,000 demonstrations yields changes of +1.12 and +4.32 percentage points in the pretrain and target scene splits. With the full Human300 corpus, the corresponding changes are +0.20 and -1.04 points; the target-scene rate decreases from 59.96\% to 58.92\%. The evaluation therefore reports both gains and regressions under their respective training and scene conditions. The series retain their own SFT baselines and do not establish a joint gain from combining Future-all, the current memory implementation, and RSI.

By specifying the lifecycle, access, and update permissions of task information, this work contributes an explicit memory contract for observation-grounded experience use. The interface specification is accompanied by an audit of the archived complete-system comparison, covering checkpoint outcomes, paired task/seed changes, task-cluster uncertainty, first-attempt accounting, planner usage, and trace-based cases. Future-all provides a complementary training-only objective with separately reported policy outcomes, extending the study from runtime context management to predictive supervision while retaining the evidence boundary between them. The resulting account connects implemented information mechanisms to the outcomes actually measured and identifies where component-level performance attribution remains unresolved.

\section{Related work and cognitive motivations}
\label{sec:related}

\subsection{Embodied foundation models and vision-language-action learning}
VLA models connect visual and linguistic representations to robot actions. OpenVLA emphasizes open training and adaptation, while $\pi_0$ combines a pretrained vision-language model with flow-matching action generation~\cite{kim2024openvla,black2024pi0}. GR00T N1 couples vision-language interpretation with a diffusion action module, and Gemini Robotics studies generalist control, embodied reasoning, and adaptation~\cite{nvidia2025gr00t,gemini2025robotics}. Xiaomi-Robotics-1 provides the pretrained executor used here~\cite{xiaomi2026robotics1}.

Our runtime study keeps the executor fixed and examines how a planner obtains historical guidance and current evidence before requesting actions. This separates improvements in action learning from changes in accessible context, tool availability, or decision computation. RoboCasa365 supplies atomic and composite household tasks for studying the resulting configurations~\cite{nasiriany2026robocasa365}.

\subsection{Grounded planning and feedback-based execution}
SayCan combines language-level task selection with skill-feasibility estimates~\cite{ahn2022saycan}. Inner Monologue incorporates feedback such as success detection and scene descriptions into subsequent language-model decisions~\cite{huang2022inner}. These works establish the importance of grounding high-level choices in an execution interface and revising them as the environment changes.

Cog-WM LHMM uses a planner--executor separation with learned skills, observation tools, and direct motion primitives. Building on feedback-grounded planning, we examine which experience and current evidence are available at each tool boundary. A historical recommendation, an observed condition, and an unverified note have different meanings; the information contract in \cref{sec:problem} identifies their carriers and update permissions. The archived policy-only comparison measures the complete system difference. The interface definitions distinguish the mechanisms involved, while the available outcomes do not identify their individual causal effects.

\subsection{Experience interfaces}
Reflexion converts task feedback into reflective text retained for later trials, providing a precedent for experience-assisted decisions without weight updates~\cite{shinn2023reflexion}. SenseNova-RoboRSI combines a shared execution runtime with experience preparation and Harness improvement~\cite{sensenova2026embodied}. RPent's dataset documentation organizes guidance by reuse scope and describes task-specific seed-0 references together with global RoboCasa guidance~\cite{rlinf_rpent_memory}. The resource provenance and pinned historical snapshot used in this report are recorded in \cref{app:repro}.

Our method concerns the interface through which such material is used. Task-scoped, paged access separates the configured frozen catalog from returned resource pages and from the episode state. Read budgets and access logs make resource disclosure inspectable, while a configured initial-read condition requires access before physical motion when resources are enabled and available. Environment feedback updates observed predicates, while planner notes retain their hypothesis source and validity. A separate implemented RSI controller specifies how lesson proposals would be evaluated and selected during development; no improvement from that controller is reported. This division makes storage, visibility, and update rules explicit without treating the underlying experience content as newly generated knowledge.

\subsection{Predictive supervision and latent world models}
\label{sec:predictive_related}
Predictive objectives can supervise images, latent representations, or action-conditioned dynamics. GR-1 unifies future-image and robot-action prediction after video pretraining~\cite{wu2023gr1}. The prediction target, token interface, teacher update, and use of predictions during execution distinguish the mechanisms considered here.

FoMoVLA combines future visual-feature reconstruction with sparse point-trajectory supervision~\cite{li2026fomovla}. Its future-feature branch decodes representations from added \texttt{<Foresight>} tokens, using a vision-encoder teacher updated by an exponential moving average (EMA). Cross-attention couples foresight to point tracking. Its inference procedure removes the auxiliary decoders while retaining the foresight tokens in the VLA input. Future-all regresses one-second-ahead teacher features from existing visual-token positions across both temporal groups, using a frozen pretrained visual teacher and a shared prediction head. This supervision preserves XR1's original input token sequence and action-expert conditioning interface during inference.

V-JEPA 2 learns video representations by predicting masked patch features from an EMA target encoder, with learned mask tokens specifying prediction locations~\cite{assran2025vjepa2}. Its action-conditioned extension, V-JEPA 2-AC, freezes the video encoder and trains a predictor conditioned on actions and end-effector states; robot control uses predictive rollouts to optimize action sequences toward an image goal. Future-all supplies auxiliary future-feature supervision during action SFT. Its teacher stays fixed, future targets preserve view, temporal-group, and spatial correspondence, and the predictor is removed for execution. Its reported evaluation concerns the resulting action policy, with no online predictive rollout added to planner context. The runtime-memory and predictive-policy results retain their separate evaluation configurations.

\subsection{Cognitive motivation and engineering interpretation}
The predictive-map account of hippocampal function links useful representations to future state relationships~\cite{stachenfeld2017map}. Theories of prefrontal function emphasize active maintenance of goals and the means of achieving them~\cite{miller2001pfc}. These perspectives motivate retaining task relations, using outcomes to organize experience, and checking whether present evidence still supports a plan.

We operationalize these motivations through inspectable information sources and update rules. The reference stage graph and cognitive-map view in \cref{app:reference_views} organize task reasoning; the implemented carriers are tool messages, observed predicate state, recent events, and planner notes. The engineering contribution is the explicit interface and its update rules. The archived complete-system results and separate Future-all series provide the reported empirical evidence; memory-mode and prompt-level attribution remain outside that evidence. Neural correspondences serve as functional motivations.

\FloatBarrier
\section{Proposed method}
\label{sec:methods}
\label{sec:problem}

\subsection{Overview}
\label{sec:overview}
\begin{figure}[htbp]
\centering
\includegraphics[width=\linewidth]{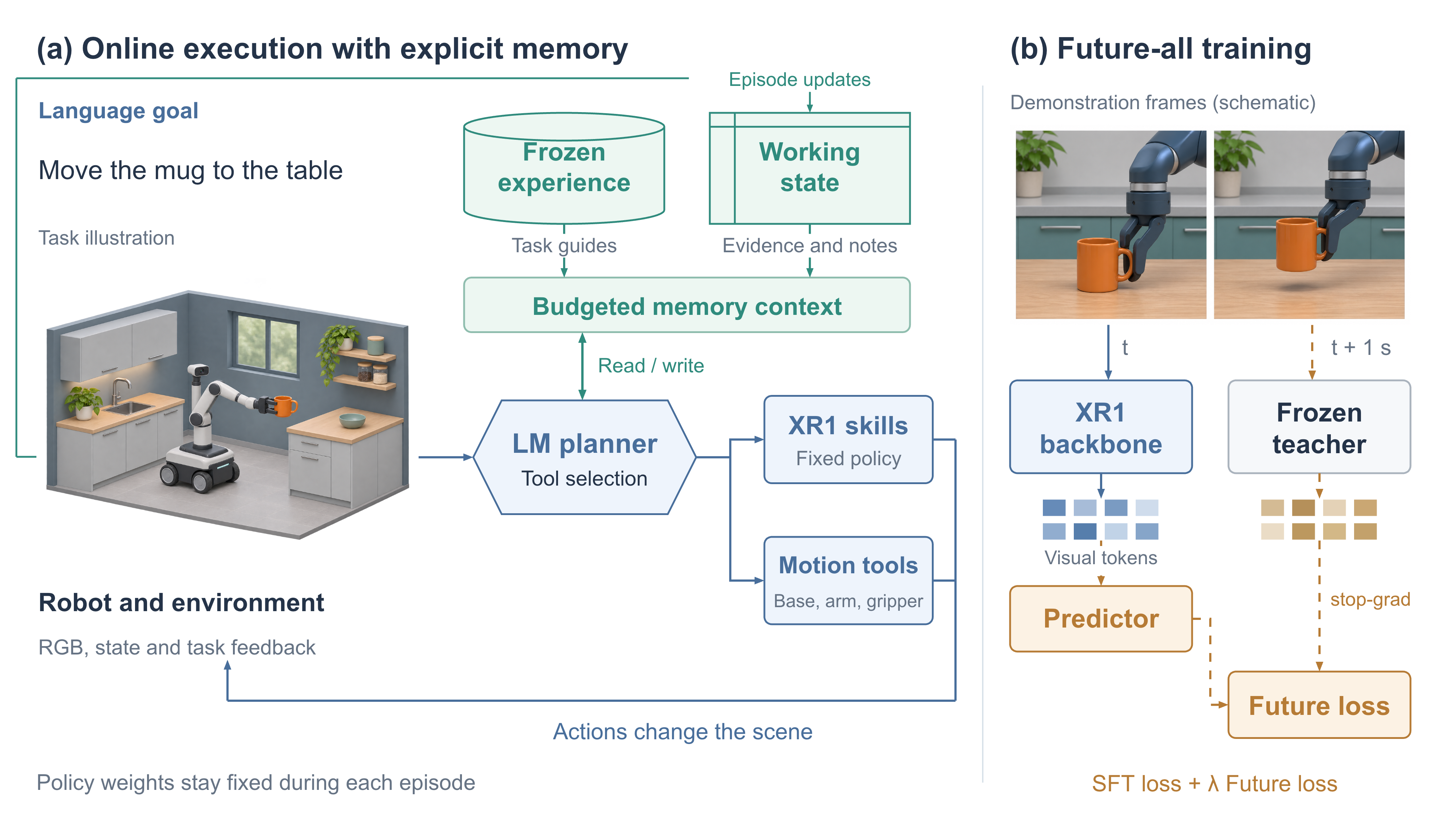}
\caption{Overview of Cog-WM LHMM. (a) Observation-grounded memory supports a language-model planner that coordinates XR1 skills and motion tools in a feedback loop. (b) Future-all adds an auxiliary offline objective using existing visual-token states and frozen-teacher targets one second ahead, alongside action SFT. The scene and frame pair are schematic illustrations.}
\label{fig:overview}
\label{fig:architecture}
\end{figure}

Cog-WM LHMM combines task-level planning, explicit experience memory, and a learned manipulation policy for long-horizon execution. \Cref{fig:overview} organizes the framework around two timescales: an online loop that uses current evidence and memory to coordinate tools, and an offline training branch that adds Future-all supervision to XR1. The episode context evolves through observations and tool interactions, while the executor checkpoint remains fixed during execution.

In the online loop in \cref{fig:overview}(a), the language goal and current feedback guide the language-model planner's tool selection. Frozen task experience supplies historical strategies through budgeted reads, while episode working state maintains observed conditions, recent tool events, and tentative notes with validity information. Environment feedback updates observed conditions; planner notes follow a separate write path and cannot overwrite those conditions or the frozen catalog. Harness dispatches either an XR1 skill, which consumes RGB history, robot state, and language, or a direct base, arm, or gripper motion. The resulting observation and execution feedback update the episode context before the next decision, allowing the planner to check progress and revise its tool choices.

The offline branch in \cref{fig:overview}(b) augments action supervision with visual feature prediction. A shared predictor maps existing XR1 visual-token hidden states to stop-gradient targets computed by a frozen visual teacher from corresponding observations one second ahead. Future-all supervises both temporal groups of the observation history and is combined with the standard action-expert SFT loss. The auxiliary objective acts directly on existing visual-token states without adding query tokens or structured-memory inputs. Future frames, the teacher, and the predictor are used only during training; inference retains the original RGB, robot-state, and language interface.

The formulation below defines the decision clocks and information boundaries. \Cref{sec:memory,sec:prediction,sec:control} detail the memory interface, predictive objective, and execution loop, respectively. The runtime and Future-all results in \cref{sec:experiments} are reported under separate study configurations.

\subsubsection{Task, decision clocks, and available information}
The robot receives a language goal $g$, task constraints $\mathcal K$, a physical-action horizon $T$, and a tool-call budget $B_{\mathrm{tool}}$. At physical time $t$, observation $o_t$ and robot-state or execution feedback $b_t$ reveal part of the environment. Long-horizon tasks couple dependent conditions across actions, locations, and object-state changes. Stage count, dependency depth, and spatial extent provide evaluation descriptors; atomic tasks can also serve as execution controls.

Planner decisions are indexed by $k$, and $t_k$ denotes the cumulative physical steps before decision $k$. A memory or observation call can leave $t_{k+1}=t_k$, while a skill or direct motion can advance physical time. The available message context $\mathcal H_k$ contains the observations, tool results, and working-state information actually supplied before that decision. Let $\mathcal L_{\mathrm{ctx}}$ be the fixed task/tool prompt and any selected RSI lesson appendix. This static prompt is distinct from the frozen resource catalog $\mathcal F_\tau$ for the current task identity $\tau$.

Catalog availability does not place its complete payload in the planner context. A query exposes the metadata it returns; a page-read operation exposes its returned text. Let $\mathcal D_k$ record resource pages disclosed up to boundary $k$, including any initial read. Their content can influence the current decision through the messages present in $\mathcal H_k$. The catalog itself is a server-side resource accessed through the configured memory tools. This distinction also separates the cumulative resource-read budget from the size of the complete planner context.

The planner chooses tool $\tau_k$ and arguments $\eta_k$. On an XR1 skill call, the executor generates an action chunk:
\begin{align}
 (\tau_k,\eta_k)&\sim\Pi_\psi\!\left(\cdot\mid g,\mathcal K,\mathcal H_k,\mathcal L_{\mathrm{ctx}}\right),\nonumber\\
 A_t=(a_t,\ldots,a_{t+H-1})&\sim\pi_\theta\!\left(\cdot\mid O_t,S_t,\ell_k\right),
 \label{eq:policy}
\end{align}
where $O_t$ and $S_t$ are sampled image and robot-state histories, $\ell_k$ is the language instruction supplied on a learned-skill call, and $H$ is the chunk length. In the archived Harness configuration, $\ell_k=g$ for every learned-skill decision: the executor retains the original episode instruction throughout execution. The planner selects tools and their execution arguments while this language input stays fixed. A tool call can request several chunks. Direct motion tools apply their arguments without invoking $\pi_\theta$. Runtime resource pages and notes condition tool selection through the planner messages; they are not additional structured inputs to the XR1 action expert.

The objective is verified task completion within physical, tool, and wall-clock limits. These budgets are recorded separately. In the archived simulator setting, the configured feedback includes native progress, success, and geometry information. This observation access is part of the evaluated configuration, as detailed in \cref{sec:observation_protocol}.

\subsubsection{Architecture and module interfaces}
\label{sec:architecture}
Harness dispatches the planner's observation, memory, learned-skill, and direct-motion requests and returns their results. The interfaces in \cref{eq:policy,eq:memory_update_contract} separate what the planner can inspect from what the XR1 executor consumes. \Cref{fig:architecture} summarizes this organization; the concrete retrieval and working-state mechanisms are specified in \cref{sec:memory}.

A learned-skill request supplies language to XR1 together with its sampled images and robot-state history. A direct motion request instead uses the corresponding tool interface. Both paths return execution evidence and consume the configured physical budget. Observation and memory tools provide information without introducing a new structured-memory input into the action expert.

The planner, executor, memory mode, prompt, tools, observations, and budgets define one evaluation configuration. \Cref{tab:study_registry} distinguishes the measured archived Harness and Future-all series from the implemented but unmeasured memory and RSI extensions. This configuration identity is retained when interpreting the effect of a particular component.

\subsubsection{Control consistency and runtime information boundaries}
A decision should use the current evidence and note-validity state supplied at its boundary. When a motion invalidates a location estimate, the working snapshot exposes that change; the planner can obtain new evidence before using the estimate again. The reference stage view additionally records which later subgoals depend on a condition that may have changed.

The memory interface preserves the meaning of evidence as it passes through the system. Historical resources describe previous executions and can inform a planner's hypotheses or intended actions, but neither the resources nor the resulting planner notes establish a current observed condition. Current environment feedback supplies that evidence and, under the configured checker, determines recorded completion. Whether the planner applies the available information correctly remains a property to assess through task outcomes and trace analysis.

The episode information set excludes offline future-frame targets and later evaluation outcomes. The catalog, selected lesson appendix, and policy parameters remain fixed throughout a final evaluation configuration. Native progress and success signals are permitted only in the explicitly described enhanced-observation setting. These boundaries connect the runtime mechanism to the comparison protocol in \cref{sec:experiments}.

\subsection{Observation-grounded experience memory}
\label{sec:memory}
Long-horizon execution requires both reusable experience and an accurate account of the current episode. Historical strategies can guide tool selection, but their coordinates and outcomes do not establish the present scene state. We therefore separate a frozen task-experience catalog from an evolving, bounded working memory. An explicit memory interface exposes both to the planner while preserving their provenance and update rules. The resulting context conditions task-level decisions; it does not introduce a new memory input to the XR1 action expert.

\begin{figure}[htbp]
\centering
\begin{tikzpicture}[font=\small]
\node[memmodule,text width=5.0cm,font=\footnotesize,minimum height=1.6cm] (frozen) at (-3.2,0) {\textbf{Frozen task experience}\\Historical strategies and resources\\Task scope and content hashes};
\node[memmodule,text width=5.0cm,font=\footnotesize,minimum height=1.6cm] (working) at (3.2,0) {\textbf{Episode working state}\\Current conditions and tool events\\Tentative notes with validity};
\node[module,text width=8.5cm,font=\footnotesize,minimum height=1.6cm] (recover) at (0,-2.7) {\textbf{Memory session and context recovery}\\Budgeted queries, verified resource pages,\\working snapshots, and access accounting};
\node[module,text width=8.5cm,font=\footnotesize,minimum height=1.3cm] (planner) at (0,-5.2) {\textbf{Planner}\\Select tools using current feedback and experience};
\draw[memflow] (frozen.south) -- (recover.north west);
\draw[flow] (working.south) -- (recover.north east);
\draw[flow] ([xshift=-13mm]recover.south) -- node[flowlabel,left] {pages and context} ([xshift=-13mm]planner.north);
\draw[flow] ([xshift=13mm]planner.north) -- node[flowlabel,right] {memory tools} ([xshift=13mm]recover.south);
\end{tikzpicture}
\caption{Implemented runtime memory interface. The environment adapter supplies observed conditions and tool feedback; planner notes remain tentative. Context recovery exposes historical pages and current state under explicit budgets. Episode activity is audited without updating the frozen catalog.}
\label{fig:memory}
\end{figure}
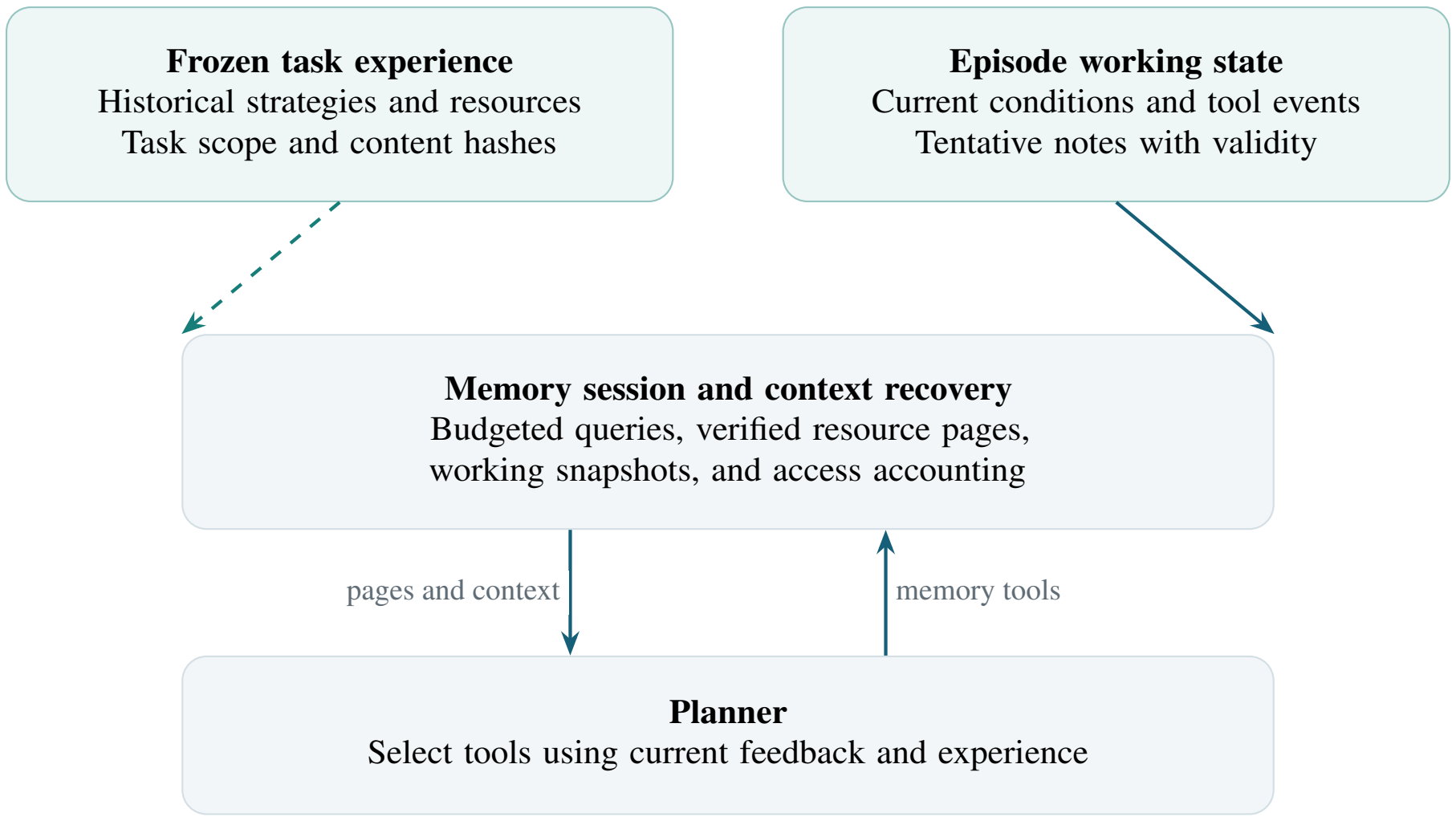

The memory architecture separates persistent experience from episodic state so that historical guidance can remain available while current evidence changes during execution. Budgeted retrieval controls how much experience reaches the planner, and an enforced read-before-motion condition records access when resources are enabled and available. Within the episode, observed conditions and planner hypotheses follow different update paths, with note invalidation and audit records exposing their status. Memory recovery is also implemented separately from planning and development-time RSI, allowing these mechanisms to be configured and evaluated independently. \Cref{fig:memory} summarizes the runtime organization.

\subsubsection{Memory lifecycle and update contract}
The implemented working state at a tool boundary is $\mathcal E_k=(P_k,R_k,N_k)$: observed conditions, recent tool events, and tentative planner notes. A tool call returns feedback $\rho_k$. The memory transition can be summarized as
\begin{equation}
 \mathcal E_{k+1}
 =U_k(\mathcal E_k,\tau_k,\eta_k,\rho_k).
 \label{eq:memory_update_contract}
\end{equation}
Here $U_k$ summarizes the mode-dependent update rules in \cref{sec:memory}; it is not an additional learned module. The tool identity and host classification identify physical motions, the returned feedback supplies observed conditions, and note-tool arguments request permitted note operations. A disabled component or an irrelevant input can leave its state unchanged.

The update rules preserve the distinction between observed conditions and planner hypotheses. Only ingested environment feedback updates $P_k$, while hypotheses, geometric estimates, and plan notes enter $N_k$ through a separate write path. A false observed predicate records an unmet condition without identifying its physical cause. Each new observation replaces the current predicate map, leaving missing entries unknown. Notes retain their source, age, and validity, and the documented expiry and motion rules can invalidate them. Earlier text can still remain in the conversation, so these flags expose current status without guaranteeing that the planner has forgotten a stale statement.

Access to historical experience follows the same explicit accounting. When frozen resources are enabled and available, the host requires a nonempty resource-page read before physical motion; tasks without resources bypass the gate. Page reads consume the shared character budget in \cref{eq:memory_read_budget}, while memory calls consume tool budget without advancing physical simulation. Satisfying the gate establishes access to advice, whose applicability must still be checked against current observations.

These rules apply within an episode whose frozen catalog remains unchanged throughout evaluation. Starting a new episode clears the working state and ingests that episode's initial observation. Development-time RSI can select a different fixed appendix between rounds, but it does not promote current notes into the frozen catalog or update XR1 inside an evaluation episode.

A command receipt, a planner statement, and verified task completion have distinct roles. The configured environment criterion determines recorded task success. A restart creates another attempt from the initial condition; it does not restore an intermediate working state. \Cref{sec:attempt_accounting} defines the corresponding outcome and retry accounting.

\Cref{app:reference_views} gives optional stage and cognitive-map annotations for interpreting task context. The runtime memory interface operates through the resource reads, working-state updates, and note-validity rules specified here.

\subsubsection{Persistent experience and episodic state}
For task identity $\tau$, let $\mathcal F_\tau$ denote the configured frozen resources. At tool boundary $k$, the working state is $\mathcal E_k=(P_k,R_k,N_k)$, where $P_k$ contains current observed conditions, $R_k$ contains recent tool events, and $N_k$ contains planner notes with source and validity metadata. The catalog persists across episodes without modification. A new episode starts with empty working state and ingests its own initial observation; notes and observed conditions are not inherited from previous episodes.

The offline importer preserves historical payloads, source revision, content hashes, and available license notices. The imported archive covers 43 tasks and 111 payload files, including strategy text, action recipes, and historical results from same-task seed-0 runs with a different executor. These resources are reference material: recipe files are read as text rather than replayed as commands, and historical success does not establish current XR1 success. The catalog is an explicitly configured data dependency, separate from the memory library itself.

\subsubsection{Budgeted retrieval and context recovery}
Retrieval first restricts the search to $\mathcal F_\tau$, then ranks resource metadata. Let $T(x)$ be the set of lowercase word tokens in text $x$, and let $m_r$ be the indexed metadata of resource $r$. The implemented score is
\begin{equation}
 s(r,q)=\lvert T(q)\cap T(m_r)\rvert
       +0.5\,\ind[\mathrm{kind}(r)=\mathrm{strategy}],
 \qquad r\in\mathcal F_\tau.
 \label{eq:memory_resource_score}
\end{equation}
Metadata includes the task, filename, and the first 2,000 content characters. Equal scores are resolved by resource identifier. A query returns at most five metadata hits; content is subsequently read by resource identifier and character offset. This deterministic, task-scoped procedure does not use embedding search, learned reranking, or cross-task retrieval.

The catalog verifies its index against a configured SHA256 hash when opened. Each resource read checks path containment and payload integrity against the pinned content hash. A resource is limited to 2\,MiB. Initial and subsequent reads share one cumulative content budget. For requested page $j$, the returned length $\ell_j$ satisfies
\begin{equation}
 0\leq\ell_j\leq\min\!\left(C_{\mathrm{page}},\,
 B_{\mathrm{read}}-\sum_{i<j}\ell_i\right),
 \qquad C_{\mathrm{page}}=4{,}000,\quad B_{\mathrm{read}}=24{,}000.
 \label{eq:memory_read_budget}
\end{equation}
These are Unicode-character budgets for returned resource content, not limits on total planner tokens, metadata responses, or audit storage. Paging controls how much historical material enters each tool response without requiring the planner to load complete trajectories.

When frozen resources are enabled and available for the current task, the host adapter blocks physical actions until at least one nonempty resource page has been read. The initial read selects the highest-ranked resource under an empty query, favoring strategy text. Tasks without resources bypass this condition. The gate establishes that experience was accessed; applicability still requires checking against live observations. Memory recovery here means exposing bounded context to the planner, not restoring a simulator state or model KV cache.

\subsubsection{Observation-grounded updates and note invalidation}
Only environment feedback updates $P_k$. The implementation retains up to 64 finite scalar progress entries and replaces the current predicate map on each observation update. Missing entries remain unknown rather than being filled from an older observation. A false predicate identifies an observed unmet condition, without assigning a physical failure cause. Recent events record the tool, boundary index, changed conditions, and reported success, with six events retained by default.

Planner notes follow a separate write path. Each note contains text, a creation boundary, an expiry boundary, a validity flag, and a source explicitly marked as a planner hypothesis. The allowed kinds are hypothesis, geometry, and plan. Notes cannot overwrite environment predicates or determine benchmark success. By default, at most eight notes are retained, each with at most 600 characters; the oldest entry is evicted when capacity is exceeded.

Validity is updated at tool-observation boundaries. A note expires once the boundary index exceeds its creation index by four. A geometry note is additionally invalidated after a tool call classified as physical by the host, even when its age limit has not been reached. The planner may explicitly invalidate a note when new evidence contradicts it. Invalid entries retain their status and reason while resident in working memory, and the audit preserves the recorded history. This conservative rule makes the need for renewed localization explicit after motion; it does not implement object tracking or geometric state propagation.

\subsubsection{Runtime integration and auditable access}
\label{sec:memory_implementation}
The standalone memory layer exposes task-memory reads, metadata queries, paged resource reads, working-state recall, note creation, and note invalidation. A session owns the episode identity, tool dispatch, and audit. Its recovery component owns retrieval and the shared read budget; the working-memory component owns observation updates and note validity. The planner and simulator are supplied by the host, so the memory implementation is reusable without either dependency.

In the Harness adapter, each observation carries a compact memory summary: resource availability, the initial-read requirement, remaining content budget, and the enabled working-state snapshot. Memory calls do not advance physical simulation, although they consume tool-call budget. Their text responses avoid retransmitting camera images. Geometry queries retain the latest scene feedback instead of treating derived coordinates as a replacement observation.

\begin{table}[htbp]
\centering\small
\caption{Memory modes and their information sources. The same interfaces support controlled comparisons of historical experience and episodic state.}
\label{tab:memory_modes}
\begin{tabularx}{\linewidth}{@{}L{2.1cm}Y Y@{}}
\toprule
Mode & Frozen task resources & Episode working state \\
\midrule
\texttt{none} & Disabled & Disabled \\
\texttt{frozen} & Queries and budgeted reads & Disabled \\
\texttt{working} & Disabled & Observed conditions, events, notes \\
\texttt{hybrid} & Queries and budgeted reads & Observed conditions, events, notes \\
\bottomrule
\end{tabularx}
\end{table}

An append-only event log records memory-tool arguments, resource hashes, returned character counts, rejected calls, and working-state snapshots when enabled. The episode summary records the policy, configuration fingerprint, read counts, and consumed characters, together with zero cross-episode writes. Hash checks establish resource identity and integrity; they do not certify that historical advice is correct. These records make actual memory access inspectable alongside task outcomes and planner cost.

\subsubsection{Evidence scope and development-time extensions}
The interfaces above describe the current modular implementation. The archived 70.60\% result instead used complete current-task reads, with no paged retrieval or explicit working-state injection. \Cref{sec:historical_memory_profile} records that compatibility profile and its implementation details.

The four modes in \cref{tab:memory_modes} are configuration capabilities. Their individual and joint task-performance effects are not identified by the archived system comparison. The measured access audit and trace cases are reported in \cref{sec:memory_audit,sec:cost_cases}; the unmeasured component questions are retained in \cref{sec:controlled_studies}.

A separate implemented RSI controller specifies how development reports could produce a fixed lesson appendix. It performs no evaluation-time update to the frozen catalog, current notes, or XR1 weights. Its lesson schema, development catalog, and acceptance rule are documented in \cref{app:rsi_protocol}; no candidate-selection or final-evaluation gain is reported. Persistent memory learning, cross-task semantic retrieval, and predictive geometric memory remain outside the implemented scope.

\subsection{Future-all visual-token predictive supervision}
\label{sec:xr1-predictive-learning}
\label{sec:xr1}
\label{sec:prediction}

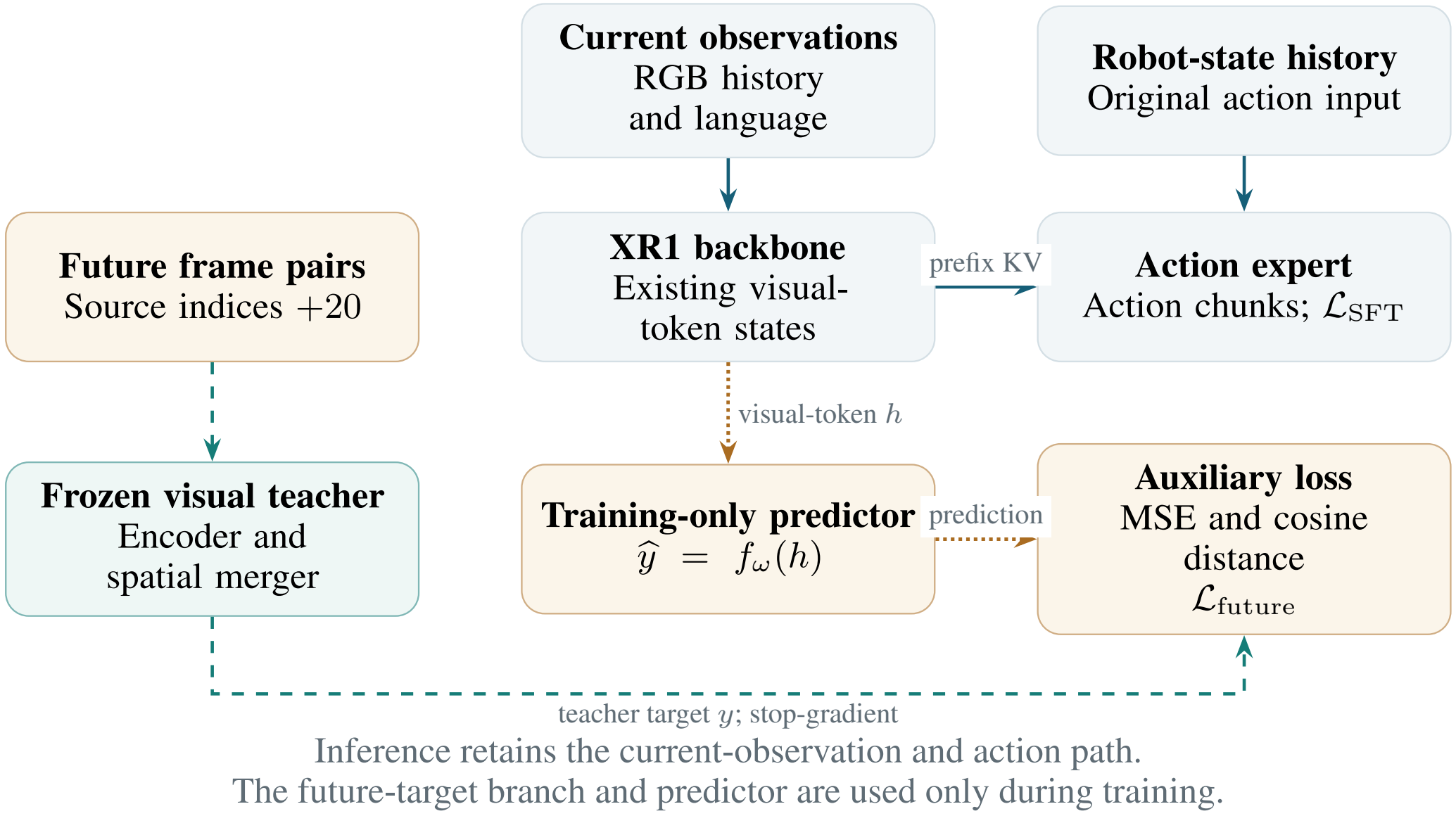
\begin{figure}[htbp]
\centering
\resizebox{.98\linewidth}{!}{\begin{tikzpicture}
\tikzset{pblock/.style={module,text width=3.25cm,font=\small,minimum height=1.3cm,inner sep=5pt}}
\node[pblock] (obs) at (0,0) {\textbf{Current observations}\\RGB history and language};
\node[pblock] (state) at (4.5,0) {\textbf{Robot-state history}\\Original action input};
\node[pblock,draw=Predict!55,fill=PredictSoft] (future) at (-4.5,-1.8) {\textbf{Future frame pairs}\\Source indices $+20$};
\node[pblock] (backbone) at (0,-1.8) {\textbf{XR1 backbone}\\Existing visual-token states};
\node[pblock] (action) at (4.5,-1.8) {\textbf{Action expert}\\Action chunks; $\mathcal L_{\mathrm{SFT}}$};
\node[pblock,draw=Memory!55,fill=MemorySoft] (teacher) at (-4.5,-4.0) {\textbf{Frozen visual teacher}\\Encoder and spatial merger};
\node[pblock,draw=Predict!55,fill=PredictSoft] (head) at (0,-4.0) {\textbf{Training-only predictor}\\$\widehat y=f_\omega(h)$};
\node[pblock,draw=Predict!55,fill=PredictSoft] (loss) at (4.5,-4.0) {\textbf{Auxiliary loss}\\MSE and cosine\\distance\\$\mathcal L_{\mathrm{future}}$};
\draw[flow] (obs.south) -- (backbone.north);
\draw[flow] (state.south) -- (action.north);
\draw[flow] (backbone.east) -- node[flowlabel,above] {prefix KV} (action.west);
\draw[predflow] (backbone.south) -- node[flowlabel,right] {visual-token $h$} (head.north);
\draw[predflow] (head.east) -- node[flowlabel,above] {prediction} (loss.west);
\draw[memflow] (future.south) -- (teacher.north);
\draw[memflow] (teacher.south) -- (-4.5,-5.35) -- node[flowlabel,below] {teacher target $y$; stop-gradient} (4.5,-5.35) -- (loss.south);
\node[font=\small,text=Muted,align=center] at (0,-6.05) {Inference retains the current-observation and action path.\\The future-target branch and predictor are used only during training.};
\end{tikzpicture}}
\caption{Future-all training and inference paths. Existing visual-token hidden states supply a training-only predictor. A frozen visual teacher encodes future frame pairs and supplies stop-gradient targets for $\mathcal L_{\mathrm{future}}$. The action expert retains its original prefix-KV and robot-state inputs. At inference, the action path uses current observations only; the future frames, teacher, prediction head, and auxiliary loss are absent. Arrows show module-level data flow, not additional token-attention permissions.}
\label{fig:future_all}
\end{figure}

We augment XR1 supervised fine-tuning with an auxiliary objective that predicts visual features one second ahead from the backbone's visual tokens. The objective supervises both temporal groups in the observation history and is referred to as Future-all. It updates the learned executor during offline training while preserving the action interface used by Harness. \Cref{fig:future_all} separates the auxiliary training branch from the action path retained at inference.

\subsubsection{Executor and observation contract}

We build the executor on Xiaomi-Robotics-1~\cite{xiaomi2026robotics1}. In the RoboCasa365 configuration, each policy decision uses language, four robot states, and four frames from each of three RGB views: left, right, and wrist. History indices are $t-6$, $t-4$, $t-2$, and $t$, clamped to the start of the trajectory. Visual and language tokens form the conditioning prefix of a causal multimodal backbone. The action expert reads the prefix KV features together with robot state and generates a chunk of $H=16$ actions. Future-all preserves this conditioning interface and the baseline correspondence between backbone and action-expert layers.

\subsubsection{Visual tokens and teacher targets}

For each view, the visual encoder groups the four sampled frames into two temporal pairs. Spatial merging produces an $8\times8$ grid for each pair, yielding $3\times2\times64=384$ visual tokens. Let $h_{t,v,j,n}\in\mathbb{R}^{2560}$ denote the final backbone hidden state at spatial position $n$ of temporal group $j$ in view $v$. The retained specification describes a shared two-layer predictor $f_\omega$ with GELU activation and dimensional path $2560\to d_{\mathrm{pred}}\to2560$. Its intermediate width $d_{\mathrm{pred}}$ was not retained in the available record (\cref{app:baseline_provenance}); the 2560-dimensional input and target features do not determine that width. The predictor maps each hidden state to a future feature:
\begin{equation}
 \widehat y_{t,v,j,n}=f_\omega(h_{t,v,j,n}),
 \qquad v\in\{1,2,3\},\quad j\in\{1,2\},\quad n\in\{1,\ldots,64\}.
 \label{eq:xr1-visual-prediction}
\end{equation}

Targets preserve the input's temporal and spatial arrangement. At the dataset's 20\,Hz sampling rate, each source-frame index is shifted forward by 20 frames. Away from trajectory boundaries, the source pairs $(t-6,t-4)$ and $(t-2,t)$ are therefore paired with $(t+14,t+16)$ and $(t+18,t+20)$. A frozen copy of the pretrained visual encoder and spatial merger encodes these future pairs. The resulting teacher features are matched to predictions at the same view, temporal group, and spatial grid position. Input and target frames use the same crop and matched augmentation parameters. This is correspondence between spatial positions, rather than tracked object identities.

\subsubsection{Joint training objective}

For prediction $\widehat y$ and stop-gradient teacher target $y$, the per-position objective is
\begin{equation}
 \ell_{\mathrm{future}}(\widehat y,y)
 =\frac{0.1}{d}\lVert\widehat y-y\rVert_2^2
  +0.9\bigl(1-\cos(\widehat y,y)\bigr),\qquad d=2560.
 \label{eq:xr1-visual-loss}
\end{equation}
Averaging over valid samples, views, both temporal groups, and spatial positions gives $\mathcal L_{\mathrm{future}}$. If either target frame in a temporal pair lies beyond the trajectory, that pair is excluded from the auxiliary loss; available action supervision is retained. Joint training uses
\begin{equation}
 \mathcal L=\mathcal L_{\mathrm{SFT}}+\lambda(s)\mathcal L_{\mathrm{future}},
 \label{eq:xr1-joint-loss}
\end{equation}
where $\mathcal L_{\mathrm{SFT}}$ is the action-learning objective in \cref{sec:sft_objective} and $s$ is the optimizer-update index. The reported coefficient schedule is
\begin{equation}
 \lambda(s)=
 \begin{cases}
 0, & s\leq434,\\
 0.02\,\dfrac{s-434}{2000-434}, & 434<s<2000,\\
 0.02, & s\geq2000.
 \end{cases}
 \label{eq:xr1-future-weight}
\end{equation}
The retained record does not explain the choice of the 434-update onset or establish a hyperparameter-selection result for this schedule; \cref{app:baseline_provenance} records that limitation. Loss normalization counts valid target pairs across distributed workers and excludes zero-weight batch padding.

\subsubsection{Gradient flow and inference}

The auxiliary loss acts directly on the existing visual-token hidden states. Gradients update the shared visual encoder, multimodal backbone, and predictor, while the teacher remains frozen. The action expert continues to use the visual--language prefix KV with the original layer correspondence. At inference, only the action policy is evaluated; the predictor, teacher, and future observations are unnecessary. The input token sequence and action-expert conditioning interface are unchanged. Harness continues to supply skill instructions and receive action chunks through the interface in \cref{sec:architecture}.

The predictor learns from future observations in recorded trajectories. It does not define counterfactual rollouts for arbitrary candidate actions, and no online predicted feature is added to the planner context. \Cref{sec:future_results} reports the independent policy-only outcomes available for this objective.

\subsection{Feedback-guided coordinated execution}
\label{sec:control}
Harness connects a language-model planner, the fixed XR1 executor, memory interfaces, and RoboCasa365. The planner selects a tool; Harness executes the request and returns observations and feedback. Learned-skill calls invoke XR1 action chunks, while direct motion tools provide a separate execution path. The evaluated agent is the complete planner, policy, observation interface, memory configuration, and tool set.

\subsubsection{Task context and planner configurations}
\begin{figure}[htbp]
\centering
\resizebox{.98\linewidth}{!}{\begin{tikzpicture}[font=\small,box/.style={draw,rounded corners,align=center,text width=3.5cm,minimum height=1cm,inner sep=6pt},arr/.style={->,>=stealth,thick}]
\node[box] (start) at (0,0) {\textbf{Initialize episode}\\Task instruction, fixed prompt,\\initial observation};
\node[box,fill=blue!7] (planner) at (0,-2.8) {\textbf{Planner}\\Read observations and tool history;\\choose next tool};
\node[box] (observe) at (-5,-5.8) {\textbf{Observation and memory tools}\\Scene feedback, resource pages,\\working-state context};
\node[box,fill=green!7] (xr) at (0,-5.8) {\textbf{XR1 skill tools}\\Fixed policy\\Robot action chunks};
\node[box] (manual) at (5,-5.8) {\textbf{Manual-control tools}\\Navigation, arm motion,\\gripper commands};
\node[box,text width=5cm] (sim) at (0,-8.8) {\textbf{Harness and RoboCasa365}\\Execute tool calls\\Return observations and\\native task feedback};
\node[box,text width=4cm] (end) at (5,-11.5) {\textbf{Episode record}\\Native success or task failure;\\errors and attempt identifiers retained};
\draw[arr] (start)--(planner);
\draw[arr] (planner)--(observe);
\draw[arr] (planner)--(xr);
\draw[arr] (planner)--(manual);
\draw[arr] (observe)--(sim);
\draw[arr] (xr)--(sim);
\draw[arr] (manual)--(sim);
\draw[arr] (sim.west)--(-8,-8.8)--node[left,align=center]{Feedback for\\next decision}(-8,-2.8)--(planner.west);
\draw[arr] (sim)--node[right,pos=.55]{Episode ends}(end);
\end{tikzpicture}}
\caption{Episode-level control. The planner chooses observation, memory, XR1 skill, or direct motion tools. Harness returns their feedback, while native task checks determine the recorded outcome in the archived simulator setting. Attempt errors and restarts are retained separately from scored task outcomes.}
\label{fig:state}
\end{figure}
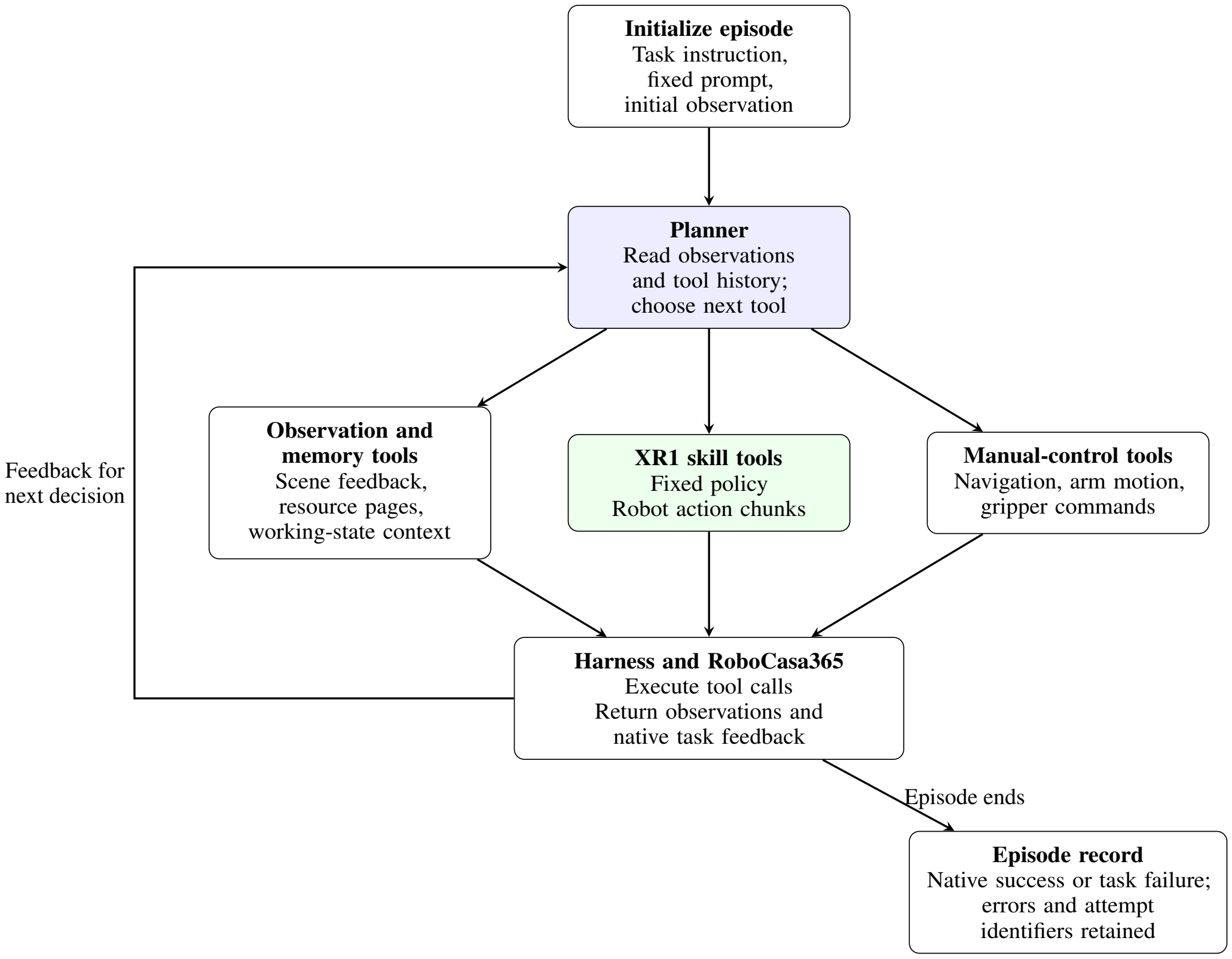

Each episode begins with the task instruction, the configured prompt, and an initial observation. The planner uses subsequent tool results to choose observations, memory operations, learned skills, and direct motions. \Cref{fig:state} shows this loop. The archived 2,500-episode Harness study uses \texttt{gpt-6-astra} with medium reasoning effort through the SDK backend. The \texttt{gpt-6.1-sol}/high configuration belongs to the separate, unmeasured RSI protocol in \cref{app:rsi_protocol}. Their roles and evidence status are distinct in \cref{tab:study_registry}.

\subsubsection{Tool execution and feedback}
The planner can request scene observations and depth-based geometry, invoke XR1 learned skills, or apply direct navigation, arm, and gripper motions. The configured memory mode adds the resource and working-state interfaces in \cref{sec:memory}. Concrete tool names and deployment routes are recorded in \cref{sec:deployment_reference}.

The XR1 service receives RGB history, robot state, and language, then returns action chunks. The adapter builds on the official Xiaomi RoboCasa365 evaluation code~\cite{xiaomi2026robotics1}. Harness applies the selected actions and returns feedback. Each learned-skill invocation retains the current task instruction; consecutive skill calls preserve observation history as execution continues. The planner can then observe again, change its tool choice or action-chunk budget, or use a motion primitive. In the archived configuration, the XR1 task-language input remains fixed; planner intervention does not imply arbitrary subgoal rewriting of the executor prompt.

The archived observation interface includes native task progress and success, simulator-derived robot pose, and grasp/contact checks used by controllers or the skill loop. These inputs define an enhanced-observation simulator study. A perception-based progress model such as Robometer is a possible component for a different observation interface~\cite{liang2026robometer}; replacing the existing checks requires an implemented adapter and measurements of detection reliability, latency, and task outcomes. A progress predictor alone does not provide all geometry and contact information used by the current tools.

\subsubsection{Runtime and study boundaries}
The archived 70.60\% result belongs to the earlier SDK-based deployment. The current CLI/HTTP implementation preserves interface compatibility and records configuration identities, but it is not the source of that historical score. \Cref{sec:deployment_reference} retains the code revision, service routing, environment, and inference settings of the refactored implementation. The two empirical series also use different executor comparisons: the archived Harness study fixes the original one-epoch checkpoint, whereas Future-all is evaluated separately as a policy-only variant.

\subsubsection{Completion, errors, and attempt restarts}
Within an episode, feedback can lead to a changed strategy or a new tool choice. This behavioral intervention is distinct from batch recovery. Once a stopped batch has no active episodes, the recovery procedure can rerun an unscored task/seed cell from its initial condition under the retained configuration. Scored successes and genuine task failures remain in the recorded result set. A restart begins a new episode rather than resuming an intermediate simulator state.

The archived result summary selects one valid outcome per task/seed cell. Its reported success rate therefore conditions on that attempt-selection procedure. The recovered attempt ledger additionally supports the first-attempt measure in \cref{sec:attempt_accounting}; cumulative discarded-attempt cost remains unreported. \Cref{sec:attempt_accounting} specifies the additional attempt-level records and metrics needed to make these quantities explicit, including separate treatment of planner/tool errors and infrastructure-invalid attempts.

\subsubsection{Execution limits and records}
\label{sec:control_implementation}
The campaign runner sets planner wall-clock limits of 1,800 seconds for atomic tasks and 3,600 seconds for composite tasks. This time includes model and network waiting as well as tool execution. The separate custom RSI agent preset sets an action timeout of 3,600 seconds and permits up to ten retries for invalid action arguments; these preset values are not asserted to be the archived Astra execution settings. These limits are distinct from the simulator's physical horizon and from a study's tool-call budget.

The host records configuration, task, seed, attempt identity, outcomes, tool traces, and the available native replay artifacts. Memory accesses have their own accounting. Deployment-specific logging and recovery details are retained in \cref{sec:deployment_reference}, and \cref{app:repro} links the records used in the historical audit.

\FloatBarrier
\section{Experiments}
\label{sec:experiments}
We organize the evidence around task success, paired outcomes and reliability, predictive-policy performance, and execution behavior. The archived system comparison and the separate Future-all policy study retain their own configurations and baselines. The current modular memory modes and development-time RSI controller have no reported component-level performance gain; the full study registry is retained in \cref{app:evaluation_audit}.

\subsection{Experimental setup}
\label{sec:platform}
The archived study evaluates the released RoboCasa365-adapted model, two XR1 SFT checkpoints, and an earlier complete Harness deployment on the RoboCasa365 \texttt{target50} task set. The 50 tasks comprise 18 atomic-seen, 16 composite-seen, and 16 composite-unseen tasks. Each configuration has 50 trials per task in the \texttt{pretrain} scene split, giving 2,500 scheduled task/seed cells. Environment seeds are $7+50i+e$, where $i$ and $e$ index tasks and trials. The reference model is the released RoboCasa365-adapted policy evaluated locally, not the unadapted 5B initialization. Task-group labels describe benchmark membership; same-task experience is available for some composite-unseen tasks, so this setting does not establish zero-shot transfer without task-level experience.

The archived SFT runs initialize from Xiaomi-Robotics-1-5B and use Human300 demonstrations from the RoboCasa365 v1.0 \texttt{pretrain} partition, excluding \texttt{target} demonstrations. Human300 contains 300 tasks, 32,043 trajectories, and 29,106,226 frames. The checkpoints stop after one epoch and 120,000 optimizer updates, respectively, and start independently from the same pretrained model. Harness fixes the one-epoch executor and adds a GPT-6 Astra planner, frozen same-task experience, enhanced simulator observations, and direct motion tools. Physical actions count toward native task horizons, and the archived Harness tool budget is 400 calls per episode. Full preprocessing, objectives, optimizer schedules, hardware, and deployment records are retained in \cref{sec:training}.

The independent Future-all series compares final one-epoch SFT and Future-all checkpoints using 5,000 demonstrations from pretrain50 or the full Human300 corpus. Each model is evaluated on the same 50-task target50 list with 50 trials per task in each of the \texttt{pretrain} and \texttt{target} scene splits. Each model/scene/data-scale condition therefore contains 2,500 policy-only episodes. Task-set membership and scene split are distinct concepts. These are policy comparisons under their own reported baselines, not Harness runs with a substituted Future-all checkpoint. The available run identities and manifest limits are recorded in \cref{app:baseline_provenance}.

\subsubsection{Outcome definitions}
For the archived table, one selected valid outcome is retained per scheduled cell. The selected-valid success rate is
\begin{equation}
 \mathrm{SR}_{\mathrm{sel}}
 =\frac{N_{\mathrm{selected\ success}}}{N_{\mathrm{selected\ valid}}}.
 \label{eq:metric}
\end{equation}
Its denominator is 2,500 for each archived configuration. A complementary first-scheduled-attempt measure is
\begin{equation}
 \mathrm{SR}_{\mathrm{first}}
 =\frac{N_{\mathrm{first\ attempt\ success}}}{N_{\mathrm{scheduled\ cells}}}.
 \label{eq:first_attempt}
\end{equation}
This denominator includes first attempts ending in errors. Scored task failures, planner/tool errors, infrastructure-invalid attempts, and successes remain separate statuses. A restart preserves the configuration and starts a new episode from the initial condition. First-attempt reliability and the effect of attempt selection are reported in \cref{sec:attempt_accounting}; record fields and adjudication details are retained in \cref{app:attempt_audit}.

\subsubsection{Observation access and comparison scope}
\label{sec:observation_protocol}
The archived Harness receives native success and progress information, simulator geometry, and additional motion tools, while the policy-only rows use their native action interface. Physical horizons are shared, but observation access and decision computation differ. The Harness row is consequently an enhanced-observation system comparison.

The official RoboCasa365 agentic submission requirements consulted on 31 October 2026 restrict an agent to policy observations and exclude ground-truth success signals during an episode~\cite{robocasa2026requirements}. The archived Harness configuration does not satisfy that observation restriction and is not presented as an official-protocol leaderboard result. A policy-observation-only variant requires a separately implemented perception interface and evaluation. Its outcome cannot be inferred from the existing 70.60\% selected-valid rate.

\subsection{End-to-end task performance}
\label{sec:archived_results}
\Cref{tab:training_evidence} compares the archived checkpoints and the complete Harness deployment under the selected-valid outcome definition. One-epoch XR1 reaches 65.00\% SR, compared with 58.20\% for the released adapted model and 62.88\% for the 120k checkpoint. Harness with the fixed one-epoch executor reaches 70.60\%.

\begin{table}[htbp]
\centering\small
\caption{Checkpoint and deployment evidence on target50. Entries report successes/selected valid trials and selected-valid SR (\%). Each row contains 2,500 selected task--seed outcomes. The Harness row adds observations, tools, and frozen same-task experience. Attempt-level accounting is reported separately in \cref{sec:attempt_accounting}.}
\label{tab:training_evidence}
\begin{tabularx}{\linewidth}{@{}L{3.6cm}YYYY@{}}
\toprule
Setting & Overall & Atomic seen & Composite seen & Composite unseen \\
\midrule
Released model reference & 1,455/2,500\newline 58.20 & 730/900\newline 81.11 & 480/800\newline 60.00 & 245/800\newline 30.63 \\
XR1 SFT, one epoch & 1,625/2,500\newline 65.00 & 784/900\newline 87.11 & 520/800\newline 65.00 & 321/800\newline 40.13 \\
XR1 SFT, 120k updates & 1,572/2,500\newline 62.88 & 757/900\newline 84.11 & 501/800\newline 62.63 & 314/800\newline 39.25 \\
Harness + one-epoch XR1 & 1,765/2,500\newline 70.60 & 791/900\newline 87.89 & 562/800\newline 70.25 & 412/800\newline 51.50 \\
\bottomrule
\end{tabularx}
\end{table}

The one-epoch checkpoint exceeds the released-model reference by 6.80 percentage points and the 120k checkpoint by 2.12 points in these runs. Additional demonstration updates did not yield a higher measured SR under the recorded schedules. The two SFT runs also change optimizer schedules and distributed configuration, so their ordering does not isolate training duration or establish overfitting.

Adding the archived complete Harness configuration changes SR from 65.00\% to 70.60\%, a difference of 5.60 percentage points. The largest group-level increase is on composite-unseen tasks, from 40.125\% to 51.50\% (11.375 points). Here \emph{unseen} identifies the benchmark task group rather than absence of same-task memory. The comparison adds planner computation, privileged observations, experience, and motion tools; the original policy baseline also lacks recorded action-sampling seeds whereas the Harness run fixes them. The result therefore describes the complete configurations. It does not isolate memory, planning, or tool effects, and no row measures the current modular memory modes, an RSI-selected prompt, or Future-all.

\subsection{Paired outcomes and first-attempt reliability}
\label{sec:paired_analysis}
\label{sec:attempt_accounting}
The same scheduled task/seed cells allow the aggregate difference to be decomposed into retained successes, improvements, and regressions. \Cref{tab:paired_outcomes} presents all 2,500 selected outcome pairs. There are 312 policy failures followed by Harness successes and 172 changes in the opposite direction, giving a net increase of 140 successes. Rounded group differences are +0.78 percentage points for atomic-seen, +5.25 for composite-seen, and +11.38 for composite-unseen tasks. Pairing matches task and environment seed; it does not guarantee bitwise-identical scenes or action-sampling streams.

\begin{table}[htbp]
\centering\small
\caption{Paired selected-valid outcomes for one-epoch XR1 and the archived Harness deployment on 2,500 scheduled task/seed cells. The matrix reorganizes the existing paired ledger; off-diagonal entries show both improvements and regressions.}
\label{tab:paired_outcomes}
\begin{tabularx}{\linewidth}{@{}Y r r@{}}
\toprule
One-epoch XR1 outcome & Harness success & Harness failure \\
\midrule
Success & 1,453 & 172 \\
Failure & 312 & 563 \\
\bottomrule
\end{tabularx}
\end{table}

A post-hoc, stratified task-cluster bootstrap quantifies descriptive uncertainty for this archived difference. Within the atomic-seen, composite-seen, and composite-unseen groups, we resample 18, 16, and 16 tasks with replacement and retain all 50 paired trials of each sampled task. Across 20,000 replicates with analysis seed 20261101, the percentile 95\% interval for the 5.60-point difference is [3.28, 8.08] percentage points. The interval is conditional on the recorded runs and task resampling. It does not estimate repeated-planner variability, remove observation and budget confounds, or identify a causal component effect; stability across independent repeated executions remains unestablished.

First-attempt accounting gives a complementary view of reliability. The archive retains 2,526 attempts for 2,500 scheduled cells, including 26 additional attempts. After the recorded adjudication, first attempts comprise 1,755 valid successes, 726 valid failures, and 19 attempts without an accepted valid outcome. Counting those 19 as non-success gives $\mathrm{SR}_{\mathrm{first}}=1{,}755/2{,}500=70.20\%$, compared with 70.60\% selected-valid success. The 19 unaccepted attempts have heterogeneous statuses and cannot all be called infrastructure faults. The first complete failure of the adjudicated faucet episode is retained; the supporting checks appear in \cref{app:attempt_audit}. First-attempt baseline reliability and cumulative discarded-attempt costs are unavailable, so no matched first-attempt improvement or full-campaign cost saving is claimed.

\subsection{Future-all policy results}
\label{sec:future_results}
\Cref{tab:future_results} reports the independent predictive-policy series. With 5,000 demonstrations, Future-all increases the reported SR from 50.40\% to 51.52\% in \texttt{pretrain} scenes and from 46.68\% to 51.00\% in \texttt{target} scenes. The corresponding differences are +1.12 and +4.32 percentage points. Full-Human300 outcomes are mixed: 63.72\% to 63.92\% in \texttt{pretrain} scenes (+0.20 points), and 59.96\% to 58.92\% in \texttt{target} scenes (-1.04 points).

\begin{table}[htbp]
\centering\small
\caption{Reported SFT and Future-all policy outcomes in the separate predictive-learning series. Entries are task-averaged SR (\%); $\Delta$ is Future-all minus the corresponding SFT baseline in percentage points. Every row has its own data-scale and scene condition. No uncertainty interval or repeated-training estimate is supplied for this series.}
\label{tab:future_results}
\begin{tabularx}{\linewidth}{@{}Y L{1.8cm} r r r@{}}
\toprule
Training data & Scene split & SFT & Future-all & $\Delta$ (pp) \\
\midrule
5,000 demos, pretrain50 & \texttt{pretrain} & 50.40 & 51.52 & +1.12 \\
5,000 demos, pretrain50 & \texttt{target} & 46.68 & 51.00 & +4.32 \\
Full Human300 & \texttt{pretrain} & 63.72 & 63.92 & +0.20 \\
Full Human300 & \texttt{target} & 59.96 & 58.92 & -1.04 \\
\bottomrule
\end{tabularx}
\end{table}

The reported pattern depends on the training and scene conditions and does not show a uniform benefit from predictive supervision. These are point estimates; the supplied series does not establish statistical significance, repeated-run stability, or a causal explanation for the difference between data scales.

Each row uses its own reported SFT baseline. In particular, the 63.72\% full-Human300 \texttt{pretrain} rate is distinct from the archived 65.00\% baseline and a separate 64.16\% one-epoch reevaluation. Those rates are not pooled. Complete Future-all run identifiers and manifests are unavailable, so their differences cannot be assigned to an unrecorded seed, checkpoint, or software change. \Cref{app:baseline_provenance} records the available identities and unresolved metadata.

\subsection{Execution behavior, cost, and case analysis}
\label{sec:cost_cases}
\subsubsection{Tool use and experience access}
\label{sec:memory_audit}
Across selected Harness episodes, XR1 tools account for 2,323,548 of 2,566,490 physical steps (90.53\%); direct motion tools account for the remaining 242,942 steps. Additional motion primitives appear in 972/2,500 episodes (38.88\%). The audited native ledger contains 26,533 tool calls, including 14,279 \texttt{xiaomi\_skill}, 1,861 \texttt{xiaomi\_arm}, and 2,150 \texttt{read\_task\_memory} calls. Of the 312 failure-to-success pairs, 170 use extra motion tools and 142 do not. These counts identify observed execution paths rather than counterfactual necessity.

The frozen experience package contains 111 files covering 43 of the 50 tasks. All 2,150 episodes on these tasks record \texttt{read\_task\_memory}; the remaining 350 episodes have no corresponding resource and concern different tasks, so they are not a no-memory control group. Experience and executor weights remain frozen, with no cross-episode writeback or RSI candidate selection. The audit establishes access, while the cases below illustrate advice-consistent behavior. Neither establishes that every recommendation was followed, that every read was useful, or that memory independently explains the 5.60-point difference.

The historical compatibility profile uses frozen full-task reads and disables paging and explicit working-state injection (\cref{sec:historical_memory_profile}). It therefore does not evaluate the newer paged retrieval, note-invalidation, or hybrid-memory mechanisms. Their four-mode definition and the unmeasured RSI protocol are retained in \cref{sec:controlled_studies,app:rsi_protocol}.

\subsubsection{Planner usage and elapsed time}
The historical \texttt{codex\_sdk} backend records numeric usage and elapsed-time fields for all 2,500 selected episodes. \Cref{tab:planner_cost} summarizes those records. Their source and scope are detailed in \cref{app:usage_scope}.

\begin{table}[htbp]
\centering\small
\caption{Historical SDK-reported planner usage over 2,500 selected episodes. Time is the planner loop including model/network waiting and tools, not isolated model inference. Token totals accumulate repeated context across requests.}
\label{tab:planner_cost}
\begin{tabularx}{\linewidth}{@{}L{4.0cm}YYY@{}}
\toprule
Quantity & Total & Median / episode & 95th percentile / episode \\
\midrule
Planner-loop elapsed time (s) & 480,958.6 & 152.75 & 475.81 \\
Input tokens & 908,484,144 & 235,536 & 999,753 \\
Cached input tokens (subset) & 849,467,264 & 214,720 & 957,389 \\
Output tokens & 2,584,874 & 791.5 & 2,497 \\
\bottomrule
\end{tabularx}
\end{table}

Mean planner-loop time is 192.38 seconds per selected episode. Summed episode time is not campaign wall time because workers run concurrently, and it excludes unselected attempts and service setup. Cached input is already included in total input; the two totals must not be added. SDK usage is not an independently reconciled billing statement. No monetary total, isolated GPU-hour cost, or matched baseline cost saving is reported, and subscription access is not treated as zero cost.

\subsubsection{Experience-consistent corrections and persistent failure}
We purposively inspect two baseline-failure/Harness-success cases with visible predicate transitions and one persistent failure. These cases illustrate mechanisms rather than estimating their prevalence. All refer to the original archived attempts, not later diagnostic reruns.

In DeliverStraw (seed 908, episode 01), native feedback after XR1 execution records \texttt{straw\_in\_glass\_cup=true} but \texttt{gripper\_far=false}. The loaded experience recommends an approximately 0.25\,m upward retreat under this condition. Astra issues \texttt{move\_delta} with $(0,0,0.25)$; 18 additional physical steps change the gripper predicate to true and terminate successfully, with 882 total steps. This is an advice-consistent tool correction; no no-memory counterfactual was run to establish that the read was necessary.

In SteamInMicrowave (seed 1517, episode 10), XR1 puts the vegetable in the bowl, places the bowl in the microwave, and closes the door, while \texttt{button\_pressed} remains false. The experience warns that the start button can require a manual press. After scene localization, Astra applies direct positioning and pressing motions; the predicate changes from false to true and native success follows. This case supports cooperation between a fixed executor, live feedback, and corrective tools, without isolating Astra from memory or depth access.

HeatKebabSandwich (seed 2057, episode 00) has no corresponding frozen resource. Its final native record has \texttt{kebab\_in\_toaster=true} and \texttt{baguette\_in\_toaster=false}, with native success false after 2,097 physical steps. This identifies an unmet observed condition. Door and timer values are absent from the saved progress map, leaving their status and the complete physical cause unknown. Planner prose and video do not supply the missing native predicate evidence. Case-record limits and source identifiers are retained in \cref{app:usage_scope,app:repro}.

\section{Discussion and limitations}
\label{sec:discussion}

\subsection{What the current evidence supports}
The archived evaluations establish measured outcomes for the released adapted policy, two SFT checkpoints, and an earlier complete Harness deployment. The 65.00\% to 70.60\% difference accompanies changes to planning, experience access, observations, and motion tools. The paired ledger and first-attempt audit make that complete-system result more interpretable without identifying individual component effects. The separate Future-all series in \cref{sec:future_results} reports policy-only comparisons at two data scales. Neither series measures the task benefit of the current modular memory modes or the RSI controller.

The one-epoch and 120k runs also change optimizer schedules and distributed configuration. Their ordering under the recorded evaluations does not establish that longer training generally degrades the policy or that the 120k checkpoint overfits. The reported loss records support numerical completion; rollout outcomes and controlled training comparisons support policy-quality conclusions.

\subsection{Memory applicability and working-state limits}
The current memory interface makes resource access, evidence sources, and note validity explicit. Its metadata score uses lexical overlap and a strategy-resource preference. It can miss relevant experience that uses different wording and can return superficially matching advice whose conditions do not hold. The initial-read gate establishes access to material, rather than semantic understanding or successful application.

Observed conditions and planner hypotheses have separate write paths. Replacing the predicate map prevents missing evidence from being silently treated as current, and motion-triggered invalidation limits reuse of stale geometry. Conservative invalidation can also require additional observation and planning. These rules do not provide object tracking, geometric state propagation, or a learned belief-state estimator. Their individual task and resource effects are not quantified by the reported outcomes.

Same-task seed-0 resources are available for 43 evaluation tasks, including some in the benchmark's composite-unseen group. That group label therefore describes the benchmark training split rather than the absence of all task-specific experience at deployment. Cross-task generalization requires source/target task separation and a separately disclosed experience catalog. A future RSI-selected appendix would introduce another form of task exposure and must retain its own development/final split; the archived Astra study did not run that selection loop.

\subsection{Observation access and real-world transfer}
Native progress, success, simulator pose, and contact feedback make the archived setting more informative than a policy-observation-only interface. The observation restriction in the official agentic protocol is discussed in \cref{sec:observation_protocol}. A real-world or protocol-aligned system needs perception-based state and completion estimates together with measurements of false completion, missed failures, and latency. Robometer supplies one relevant progress-prediction approach~\cite{liang2026robometer}, but a complete replacement of the present geometry and checking tools remains an implementation and evaluation task.

\subsection{Reliability, statistical uncertainty, and cost}
Selected-valid success and first-attempt reliability answer different questions. Planner/tool errors and infrastructure restarts can change the set of scored attempts and the resources spent obtaining them. The reconstructed archive reports 70.20\% first-attempt success and 70.60\% selected-valid success, with 26 additional retained attempts. \Cref{sec:attempt_accounting} preserves the adjudicated first complete failure and distinguishes unaccepted attempts from scored failures. Cumulative retry cost and a matched baseline first-attempt analysis remain unavailable.

The recovered paired ledger supports the descriptive task-cluster interval in \cref{sec:paired_analysis}, and all 2,500 selected historical SDK episodes expose usage fields. These additions strengthen traceability, but neither the interval nor the token totals establish repeated-run stability, causal module effects, or monetary savings. Model and action randomness, enhanced observations, and extra computation remain confounds. The reported evidence does not establish stability across independent repeated runs. The complete loop time includes model/network waiting and tool execution; a resource-character limit does not establish low latency or low overall cost.

\subsection{Predictive learning and cognitive interpretation}
The smaller-data series reports higher SR with direct supervision of visual tokens in both evaluation scene splits. The Human300 series reports mixed changes, so the observations are consistent with data amount and coverage mattering to the choice of auxiliary objective. One interpretation is that prediction supplies a useful representation-learning signal when demonstrations are limited, while the action-learning objective already captures part of that information at full scale. This is a possible representation-learning interpretation, rather than an identified cause. The supplied series does not resolve the roles of optimization schedules, prediction horizon, loss weight, or training variability, and its point estimates should not be used to claim statistical significance.

The cognitive-map tuple organizes task-relevant relations at the interface level, and metacognitive coordination denotes feedback-dependent tool and information selection. Cognitive and executive-control theories motivate these functional roles without establishing correspondence to particular neural circuits. The empirical claims in this report concern the explicitly described robot configurations and recorded task outcomes.

\Needspace{24\baselineskip}
\section{Conclusion}
\label{sec:conclusion}
Cog-WM LHMM connects an XR1 executor with task-level planning, tool feedback, and explicit memory interfaces for long-horizon mobile manipulation. Frozen experience, current observed conditions, and tentative planner notes have distinct information roles. Future-all provides a separate offline learning path by matching future teacher features from existing visual-token hidden states while preserving the action interface at inference.

The archived RoboCasa365 target50 comparison reports 65.00\% selected-valid success for one-epoch XR1 and 70.60\% for an earlier complete Harness deployment. Its paired outcomes yield a descriptive task-cluster 95\% interval of [3.28, 8.08] percentage points for the 5.60-point difference. Reconstructed first-attempt success is 70.20\%; selected-episode action accounting, planner usage, and trace cases describe how that deployment operated. These findings concern the complete enhanced-observation configurations, including their additional experience and motion tools.

The separate Future-all policy series observes +1.12 and +4.32 percentage-point changes with 5,000 demonstrations, compared with +0.20 and -1.04 points under full-Human300 training in the corresponding scene splits. Predictive supervision therefore has mixed outcomes across the reported settings. The current modular memory and development-time RSI controller remain implemented extensions with unmeasured individual task benefits. Together, the interface specification and the two empirical series establish what information the system can use, what outcomes have been recorded, and which component-level conclusions remain outside the available evidence.

\FloatBarrier
\label{end:maintext}
\clearpage
\bibliographystyle{unsrtnat}
\bibliography{references}

\clearpage
\appendix
\FloatBarrier
\section{Notation and terminology}
\label[appendix]{app:notation}
\begin{longtable}{@{}L{3.7cm}L{\dimexpr\linewidth-3.7cm-2\tabcolsep\relax}@{}}
\caption{Notation and implementation roles.}\label{tab:notation}\\
\toprule
Symbol/name & Definition \\
\midrule
\endfirsthead
\toprule Symbol/name & Definition \\ \midrule
\endhead
\bottomrule\endfoot
$g,\mathcal K$ & Language goal and task constraints. \\
$k,t,t_k$ & Planner/tool boundary, physical-action time, and cumulative physical steps before boundary $k$. \\
$o_t,b_t,a_t$ & Observation, robot-state or execution feedback, and physical action. \\
$\Pi_\psi,\pi_\theta$ & Planner tool-selection policy and XR1 action-chunk policy. Their weights remain fixed during evaluation. \\
$\tau_k,\eta_k,\ell_k$ & Selected tool, tool arguments, and learned-skill language input; $\ell_k=g$ in the archived Harness configuration. \\
$\mathcal H_k,\mathcal L_{\mathrm{ctx}}$ & Available planner messages and the fixed task/tool prompt with any selected RSI appendix; unread catalog payload is excluded. \\
$O_t,S_t,A_t,H$ & Sampled image history, state history, action chunk, and chunk length; $H=16$ in the described XR1 contract. \\
$T,B_{\mathrm{tool}}$ & Physical-action horizon and tool-call budget. Wall-clock limits are specified separately. \\
$\mathcal P,u_i$ & Reference stage graph and a stage with subgoal, conditions, verification rule, and recovery options. \\
$\mathcal C_k$ & Reference task-context view at tool boundary $k$, with entity/relationship annotations, progress evidence, and available working context. \\
$\mathcal F_\tau$ & Frozen resources for a task identity $\tau$; distinct from tool choice $\tau_k$. \\
$\mathcal E_k=(P_k,R_k,N_k)$ & Explicit episode working state: observed conditions, recent tool events, and tentative planner notes. \\
$\mathcal D_k$ & Resource pages disclosed through read results up to boundary $k$; their current availability is represented by planner messages. \\
$\rho_k,U_k$ & Returned tool feedback and the summary operator for mode-dependent memory updates. \\
$C_{\mathrm{page}},B_{\mathrm{read}}$ & Per-page and cumulative returned-resource character budgets: 4,000 and 24,000. \\
$h_{t,v,j,n},\widehat y_{t,v,j,n},y_{t,v,j,n}$ & Backbone visual-token hidden state, predicted future feature, and frozen teacher target for view $v$, temporal group $j$, and spatial position $n$. \\
$v,j,n$ & View index (three cameras), temporal-group index (two frame pairs), and spatial index (64 positions per group). \\
$\mathcal L_{\mathrm{SFT}},\mathcal L_{\mathrm{future}}$ & Action-learning objective and auxiliary future-feature objective. \\
Harness & Host runtime that dispatches planner requests, learned skills, memory operations, and direct tools. \\
RSI & Implemented development-time lesson proposal and selection protocol; no task-performance improvement from this controller is reported. \\
Future-all & Auxiliary future-feature supervision applied to both temporal groups at all visual-token positions. \\
XR1 & Xiaomi-Robotics-1-based learned action executor. Future-all adds an offline prediction objective at existing visual-token positions. \\
\end{longtable}

\section{Reproducibility and evidence register}
\label[appendix]{app:repro}
\subsection{Archived record identifiers}
\begin{table}[htbp]
\centering\small
\caption{Identifiers associated with the reported summaries. Complete release hashes, dependencies, and artifact locations are additional requirements for independent reproduction.}
\label{tab:reproconfig}
\begin{tabularx}{\linewidth}{@{}L{3.3cm}Y@{}}
\toprule
Record & Identifier or reported provenance \\
\midrule
Released-model evaluation & \path{pretrain_target50_20260929} \\
One-epoch SFT evaluation & \path{sft1epfull_target50_20261010} \\
120k SFT evaluation & \path{sft120k_target50_20261012} \\
Earlier Harness deployment & \path{full2500-sft1-astra-memory-20261022-v4} \\
Harness outcome/accounting summaries & \path{final_report.json}; \path{audit_tool_accounting.json}; \path{analysis/final-execution-flow-stats.json} \\
SFT configuration/export records & \path{training_config.yaml}; \path{snapshot_provenance.json}; \path{export_manifest.json}; 120k audit \path{validation/training_config_audit.json} \\
Current memory implementation & Harness branch \texttt{ld}, revision \path{3344208a7966b977df4197a980b44ea90f350dcd} \\
Experience source & \path{RLinf/RPent-memory}, \path{robocasa/results/}, source revision \path{551fc3157b3e56b40a3d3a3b4c7ff81721ebe89b}~\cite{rlinf_rpent_memory} \\
Experience packaging & RoboCasa365 task-specific material packaged for SenseNova-RoboRSI~\cite{sensenova2026embodied}; the described import has 43 tasks and 111 payloads \\
\bottomrule
\end{tabularx}
\end{table}

The archived Harness accounting selects one valid outcome per task/seed cell and includes the final accounting selection for \path{17-TurnOnSinkFaucet-e44}, attempt \texttt{01}. Discarded attempts must remain in the attempt ledger and must not be double-counted in the selected-valid aggregate. These record names preserve the relationship among summaries; they do not substitute for the original traces or a public release manifest. The upstream memory revision and each study's imported catalog hash must be recorded separately; a later mutable dataset revision is not an equivalent source.

\subsection{Baseline identities across evaluation series}
\label[appendix]{app:baseline_provenance}
\begin{table}[htbp]
\centering\small
\caption{Provenance of the SFT baselines. Unavailable identifiers denote missing record linkage, not a measured zero or an inferred explanation of a rate difference.}
\label{tab:baseline_provenance}
\begin{tabularx}{\linewidth}{@{}L{2.9cm}Y Y@{}}
\toprule
Series & Available identity & Reported SFT baseline / setting \\
\midrule
Archived one-epoch policy & \path{sft1epfull_target50_20261010} & 65.00\%; Human300, target50 tasks, \texttt{pretrain} scenes; \cref{tab:training_evidence} \\
Separate reevaluation & Run identifier and full manifest not supplied & 64.16\%; retained separately from the archived baseline \\
Future-all, 5,000 demos & Final one-epoch SFT/Future-all checkpoints described; immutable run and checkpoint identifiers not supplied & 50.40\% in \texttt{pretrain} and 46.68\% in \texttt{target} scenes; 5,000 pretrain50 demonstrations \\
Future-all, Human300 & Final one-epoch SFT/Future-all checkpoints described; immutable run and checkpoint identifiers not supplied & 63.72\% in \texttt{pretrain} and 59.96\% in \texttt{target} scenes; full Human300 \\
\bottomrule
\end{tabularx}
\end{table}

For each Future-all condition, the supplied summary identifies the data scale, scene split, final one-epoch checkpoint comparison, target50 task set, and 50 trials per task. It does not provide the full seed lists, training/configuration manifests, checkpoint hashes, or paired trial ledgers needed to establish identity with the archived policy runs. The archived training recipe in \cref{sec:training} therefore remains a documented recipe for that series, rather than an assumed complete configuration for every row of \cref{tab:future_results}. No new cause for the 65.00\%, 64.16\%, and 63.72\% differences is inferred.

The retained Future-all description specifies two predictor layers, GELU activation, and 2560-dimensional source and target features, but does not preserve the intermediate width $d_{\mathrm{pred}}$. It reports the loss-weight ramp in \cref{eq:xr1-future-weight}, without a retained rationale for its 434-update start. The original training implementation is unavailable for source-level verification. We therefore preserve the reported architecture family and schedule while leaving the missing width and selection rationale unspecified.

\subsection{Configuration manifest and attempt ledger}
An independently reproducible release needs the full source revision, dependency and simulator versions, dataset identity, checkpoint location and hash, export configuration, and the planner's exact model ID and settings. Record the observation/action interface, physical and tool budgets, timeout rules, memory mode, experience-index hash, prompt identity, and task/seed catalog for each study. The abbreviated GPT-6 Astra name in the archived summary does not identify an immutable API snapshot.

For an execution of the RSI protocol, the provenance record would link the 34 development task identities, the final task/seed catalog, original and retained prompt hashes, candidate results, and the acceptance decision. The present paper documents the five development seeds and catalog size, with no reported RSI candidate outcomes or final scores. No 34-task, 25-seed factorization is inferred solely from the specified 850-cell total.

Each attempt ledger row should identify the scheduled cell, attempt index, start/end status, success/failure or error category, configuration fingerprint, selection reason, native step count, tool calls, and elapsed time. Link planner traces, memory-access logs, and replay artifacts by these identifiers. Per-task paired outcomes support the uncertainty analysis in \cref{sec:experiments}. The reconstructed first-attempt counts and paired task-cluster interval are reported in \cref{sec:attempt_accounting,sec:paired_analysis}. Discarded-attempt costs and repeated-run planner variability remain unreported.

\subsection{Recovered historical evidence and reproduction boundaries}
\label[appendix]{app:historical_evidence}
The historical paired-outcome, attempt-accounting, and usage audit uses the archived full run only. The separate predictive-policy outcomes are reported in \cref{sec:future_results}. The paired ledger is \path{comparison_snapshots/task-comparison-1792758099.json}; \path{cases/<cell>/latest.json} identifies each selected attempt, and \path{attempt-01/result.json} retains the original first-attempt status. The recorded faucet adjudication must be applied before aggregating first-attempt validity. Selected-episode SDK usage is read from \texttt{planner\_stats}; executed tools and physical steps use the native accounting ledger. Absent values must remain missing rather than being interpreted as zero.

\begin{table}[htbp]
\centering\small
\caption{Content identities used for the post-hoc archive audit. The architecture revision is separate from the source snapshot that produced the historical result.}
\label{tab:archive_hashes}
\begin{tabularx}{\linewidth}{@{}L{3.2cm}Y@{}}
\toprule
Artifact & SHA256 (concatenate both lines) \\
\midrule
Final outcome report & \texttt{59561d3339f6e67a924b7e2a8d23ae91}\newline\texttt{dbe83536cb5b25a536b065d46c50720a} \\
Run manifest & \texttt{b6540dfa7c914de4b6eafaff25ea8515}\newline\texttt{4b8cd0cc2b8fd042467cdb20c3d36632} \\
Paired task/seed ledger & \texttt{bb611e27b197a5c99bb1288a188eaf61}\newline\texttt{65a15b8cd9637530b13b444a6cc43693} \\
Native tool audit & \texttt{1d151bbf46f0c503dbbc4eede98f2271}\newline\texttt{c28c73d8ae87c89df3c2fa1bd049fb5d} \\
\bottomrule
\end{tabularx}
\end{table}

For the paired interval, group the task-level success-count differences by benchmark group, resample task identities with replacement within each group, retain all 50 paired cells of each drawn task, and divide the summed difference by 2,500. Use 20,000 draws from Python's \texttt{random.Random(20261101)} and linearly interpolated 2.5th/97.5th percentiles. This fully specifies the reported post-hoc task-resampling calculation; it does not substitute for independent repeated executions.

Case evidence is linked to original attempt \texttt{01} for \path{18-DeliverStraw-e01}, \path{30-SteamInMicrowave-e10}, and \path{41-HeatKebabSandwich-e00}. Each native archive's \path{episode/states/states.json} records the command and observed progress transitions. These cases were chosen for interpretable corrective transitions and a contrasting failure, not sampled to estimate a recovery frequency. Historical depth/world-coordinate NPZ files contain observations, not complete per-physics-step action trajectories. Available video and coarse state records must not be described as a complete action replay, and later instrumented reruns are separate evidence.

An external reproduction package still needs redistribution-ready source/environment snapshots, checkpoint acquisition instructions and weight hashes, immutable prompt and experience-catalog identities, the full task/seed catalog, and the selected plus excluded attempt ledger. The local checkpoint path names an artifact rather than a public download. Authentication details and subscription credentials are not reproduction artifacts. Freeze model ID/reasoning settings, memory mode/read style, image preprocessing, attention backend, inference seeds, physical/tool horizons, renderer/GPU mapping, and restart rules in the run manifest. Report an unavailable immutable cloud-model revision explicitly. The present hashes and records support audit of this run; they do not claim a completed public release or bitwise reproduction.

\subsection{Reference episodic record schema}
\label[appendix]{app:schema}
The file \path{schemas/episode.schema.json} is a proposed format for later trajectory curation. Its event IDs, state summaries, actions, outcomes, evidence references, and provenance fields are not the runtime memory API or the RSI lesson JSON contract. The implemented memory state and paged-resource interface are defined in \cref{sec:memory}; RSI lessons use the task, advice, and evidence fields documented in \cref{app:rsi_protocol}. Embeddings, calibrated confidence, and a general recovery-manager message schema are not implied by the presence of this reference file.

\FloatBarrier
\Needspace{30\baselineskip}
\section{System card}
\label[appendix]{app:card}
\begin{table}[H]
\centering\small
\caption{System scope and available evidence for this report.}
\begin{tabularx}{\linewidth}{@{}L{3.4cm}Y@{}}
\toprule
Item & Description \\
\midrule
Name & Cog-WM Long-Horizon Mobile Manipulation (LHMM); short name Cog-WM LHMM \\
Intended use & Research on household mobile manipulation, experience-informed task control, and predictive representation learning \\
Execution components & Language-model planner; fixed XR1 action executor; observation and direct motion tools; configured runtime memory \\
Memory/update scope & Frozen task resources, episode evidence and tentative notes; a separate implemented RSI prompt-update protocol; fixed weights and catalog within each evaluation configuration \\
Training evidence & Human300 SFT from Xiaomi-Robotics-1-5B; one-epoch and 120k runs with the configurations in \cref{sec:training} \\
Archived task evidence & 2,500 selected-valid target50 outcomes per row; 65.00\% for one-epoch XR1 and 70.60\% for the earlier enhanced-observation Harness \\
Observation access & Archived Harness uses simulator-derived geometry, native progress and success checks, and extra motion tools; distinct from the official policy-observation-only agentic protocol \\
Unmeasured component effects & Current modular memory modes and custom RSI final comparison; cumulative retry costs, repeated-planner variability, and joint Future-all/Harness effects \\
Predictive evidence & Future-all has a specified offline objective and separate policy outcomes in \cref{tab:future_results}; online semantic prediction and adaptive KV fusion are outside the implemented and evaluated scope \\
Data and release requirements & Preserve base-model and imported-resource attribution/licenses; release full configuration hashes, task/seed lists, attempts, and source artifacts \\
Deployment scope & Simulation research; real-robot transfer and perception-based replacement of simulator checks require separate validation \\
\bottomrule
\end{tabularx}
\end{table}

\clearpage
\section{Implementation and deployment records}
\label[appendix]{app:implementation}

\subsection{Memory package and historical compatibility}
\label[appendix]{sec:historical_memory_profile}
The general interfaces above are distinct from the historical compatibility profile in revision \texttt{3344208} of branch \texttt{ld}. This profile sets \texttt{mode=frozen} and \texttt{read\_style=historical\_full\_task}. It exposes \texttt{read\_task\_memory}, preserving the complete current-task payload, file ordering, and archived presentation rather than paginating the response. When task resources exist, a read is required before physical execution. The profile does not inject explicit working state, expose note tools, or write experience across episodes. The general paged-read character limits are therefore not the historical full-task read protocol.

The implementation resides in the independently installable \texttt{roborsi\_memory} package, with \texttt{roborsi.memory} retained as a compatibility import. \texttt{MemorySession} owns episode scope and audit; \texttt{MemoryRecover} restores task context through \texttt{TaskMemoryCatalog} and \texttt{SkillCatalog}; \texttt{EpisodeMemory} owns optional current conditions, events, and notes. The host supplies observations and tool execution, while the separate RSI controller owns development-time prompt proposals and selection. Context recovery neither trains the policy nor optimizes the planner prompt.

This separation allows historical full-task reads to be tested without enabling new memory semantics. Disabling resources gives a candidate no-memory control, whereas working/hybrid modes and paged retrieval require separately declared comparisons. Preserving the interface does not by itself establish numerical reproduction of the archived 70.60\% result.

\subsection{Tool adapters and deployment routing}
\label[appendix]{sec:deployment_reference}
The planner can inspect the scene with \texttt{view\_env\_state}, request depth-based geometry through \texttt{back\_project\_batch} and \texttt{query\_world\_map}, and invoke learned skills using \texttt{xiaomi\_skill} or \texttt{xiaomi\_arm}. Direct motion tools include \texttt{navigate\_to}, \texttt{move\_base}, \texttt{move\_to}, and gripper commands. The configured memory mode adds the resource and working-state interfaces described in \cref{sec:memory}.

The current architecture reference is Harness branch \texttt{ld}, revision \texttt{3344208}. The entry point \path{scripts/robocasa_xiaomi/memory_eval.py} prepares a frozen run manifest, serves remote workers, runs scheduled cases, and produces reports. A local case runner and embodied bridge expose the historical independent MCP tools to a ChatGPT-authenticated Codex CLI planner. Requests travel through the local MCP bridge and SSH-forwarded HTTP service to a remote RoboCasa adapter, which owns the persistent episode, memory gate, physical budget, and native scoring. Eight L20 workers each host an XR1 model replica under the \texttt{robocasa} conda environment.

The XR1 service loads the fixed checkpoint \path{/root/xiaomi_sft_1_epoch_robocasa365} through the Xiaomi processor/model interface. The recorded execution configuration uses BF16/eager attention, three RGB views, four history frames at stride two, and 16 executed actions per replanning chunk; the historical call limit is 40 chunks and the episode tool budget is 400. Both learned-policy actions and direct tool motions count against the native physical horizon. These integration components extend SenseNova-RoboRSI planning/tool abstractions and the official Xiaomi RoboCasa evaluation interface; simulator success remains defined by RoboCasa365.

The historical 70.60\% result was obtained with the archived SDK-based deployment, not measured by the refactored CLI/HTTP code. Historical tool-name/schema and response compatibility, fixed configuration manifests, and preserved attempt accounting are intended to reduce interface drift. They do not guarantee identical cloud-planner decisions, GPU rendering, or action trajectories. The standalone memory module and offline RSI controller remain separate from the case scheduler and XR1 executor.

Harness records batch plans, case outcomes, planner/tool traces, service logs, and available native replay artifacts. A network admission check gates new episodes while active episodes can continue. Memory-access accounting records its own reads and episode-state updates. Complete releases should connect these records by study, configuration, task, seed, and attempt identifier as specified in \cref{app:repro}.

\clearpage
\section{RSI protocol and unmeasured component questions}
\label[appendix]{app:extensions}
The following records preserve implemented controller behavior and reference comparison definitions. They are not additional empirical results. Runtime-memory and RSI task effects remain unmeasured in this paper; the available predictive-policy outcomes are given separately in \cref{sec:future_results}.

\subsection{Implemented RSI protocol}
\label[appendix]{app:rsi_protocol}
Runtime memory and offline RSI have distinct update paths. The RSI controller consumes development reports and incumbent lessons, proposes a replacement lesson set, and evaluates the resulting prompt. It does not automatically rewrite the frozen experience catalog or promote episode notes. Conversely, runtime context recovery performs no prompt optimization or model-weight update.

The implemented custom campaign protocol specifies 34 tasks with development seeds 1001--1005, yielding 170 cells. Reports retain task/seed identities, native outcomes, and bounded action-feedback tails: the last eight lines of each trajectory, at most 5,000 characters per line, and a final 1,400-character case summary. The controller requires complete, distinct development cells with scored outcomes before optimization. A proposal contains 1--12 lessons, each with task, advice, and evidence fields; advice is limited to 1,500 characters and cites 1--5 allowed development task/seed pairs. These checks establish format and eligible provenance, not semantic correctness.

Within the specified protocol, proposed lessons are appended to the original planner prompt with task labels; this appendix has no selective retrieval. The configuration specifies two candidate rounds on the same development catalog. A candidate replaces the incumbent only with strictly more successes and no more errors. Requests, responses, validated proposals, and committed prompt identities support inspection and restart. Any retained prompt would be frozen for the specified separate 850-cell final evaluation, whose traces do not update the lessons. This development procedure is distinct from enabling the runtime memory modes in \cref{tab:memory_modes}. It was not executed in the archived Astra study; candidate acceptance and final RSI gains remain unmeasured in this report.

\paragraph{Campaign integration.}
RSI operates between development batches. A separate optimizer receives the original prompt, incumbent lessons, and bounded development outcomes, then proposes a replacement lesson set. The controller validates its structure and permitted evidence references, evaluates the candidate, and retains an improvement according to the declared rule. The controller uses the 34-task, 170-cell development catalog and two candidate rounds defined above.

The documented final comparison assigns 850 cells to each of the baseline and selected prompts. Final outcomes and the complete final task/seed matrix are not reported in the present evidence set. Candidate selection uses development outcomes; final evaluation traces do not revise the selected appendix, frozen experience catalog, or executor weights. The experiment registry separates this specified campaign from the earlier GPT-6 Astra deployment, which performed no RSI candidate-generation or selection loop.

\subsection{Reference component questions}
\label[appendix]{sec:controlled_studies}

\begin{table}[htbp]
\centering\small
\caption{Reference component questions and matched comparison definitions. H1 and H2 have no reported task outcomes. H3 identifies the attribution question associated with the separate point estimates in \cref{sec:future_results}; its full matching conditions are not established by the supplied run records.}
\label{tab:rq}
\begin{tabularx}{\linewidth}{@{}L{1.0cm}Y Y@{}}
\toprule
Hyp. & Matched comparison & Principal measurements \\
\midrule
H1 & Four runtime modes under one planner, policy, prompt, observation interface, and task/seed matrix & Task success; physical/tool cost; resource reads; note invalidation \\
H2 & Original versus selected lesson appendix with fixed memory mode and evaluation configuration & First-attempt and selected-valid success; errors; task-level differences; prompt cost \\
H3 & Same SFT data, initialization, update budget, and evaluation interface, with/without future prediction loss & Task-averaged success rate and its change with future-feature supervision across training-data scales and scene splits. \\
\bottomrule
\end{tabularx}
\end{table}

For H1, let $f,w\in\{0,1\}$ indicate frozen resources and explicit working state. The four modes correspond to $S_{00}$ (none), $S_{10}$ (frozen), $S_{01}$ (working), and $S_{11}$ (hybrid). The planner's ordinary within-episode conversation remains available in every mode. A resource read establishes access, while the comparison tests its task-level value. The interaction contrast is
\begin{equation}
 I_{FW}=S_{11}-S_{10}-S_{01}+S_{00}.
 \label{eq:interaction}
\end{equation}
This contrast is defined on a common task/seed matrix and may be expressed as a proportion or in percentage points. It has not been estimated from the reported evidence. The hybrid mode having the highest rate alone is insufficient evidence of a positive interaction.

For H2, the implemented RSI controller specifies two candidate rounds on 34 development tasks with five seeds each (170 cells per round), followed by a frozen-prompt comparison on a separate 850-cell final catalog per prompt. Candidate generation, scoring, and acceptance were not run as part of the archived 70.60\% study, and no RSI performance improvement is reported. The specified protocol restricts candidate selection to development cells and requires a distinct final catalog with disclosed overlap checks. Its comparison definition fixes planner model/settings, XR1 checkpoint, memory mode, tools, observations, physical/tool limits, and retry rules; candidate acceptance and development outcomes are distinct from final results. Use of task-labelled lessons tests experience-assisted execution on the disclosed task exposure; cross-task transfer requires a distinct held-out-task design.

For H3, the reference comparison holds SFT data, pretrained initialization, update budget, and evaluation interface fixed while changing auxiliary future-feature supervision. \Cref{tab:future_results} contains the available condition means. The incomplete run linkage in \cref{app:baseline_provenance} prevents verification of every matching condition and prevents pooling those baselines with the archived policy series. The reference definition is retained to delimit attribution, rather than to imply additional completed tests.

\clearpage
\section{Archived executor training and deployment}
\label[appendix]{app:training}
\label[appendix]{sec:training}
This appendix records the archived demonstration-training and deployment configurations. XR1 parameters change offline; Harness fixes the checkpoint, while runtime memory and development-time lesson selection have separate update paths. Quantitative outcomes and the Future-all objective appear in \cref{sec:archived_results,sec:xr1-predictive-learning}.

\subsection{Training-data organization and preprocessing}
\label[appendix]{sec:training_data}

We initialize the executor from Xiaomi-Robotics-1-5B and train on the Human300 demonstrations in the RoboCasa365 v1.0 \texttt{pretrain} partition. The corpus contains 300 tasks (65 atomic and 235 composite), 32,043 trajectories, and 29,106,226 frames sampled at 20\,Hz. It contains human demonstrations rather than generated trajectories; demonstrations from the \texttt{target} partition are excluded. The RoboCasa365 benchmark name therefore does not imply that 365 tasks are used for SFT.

A shared data contract aligns demonstration conversion, training, and deployment. Each sample contains the current language instruction, three RGB views (left, right, and wrist), and proprioception at $t-6,t-4,t-2,t$. Indices preceding the trajectory are clamped to its first frame, and sampling never crosses trajectory boundaries. Images are center-cropped to 95\% of their extent and resized to the input resolution; training additionally applies brightness, contrast, and saturation augmentation. Evaluation retains the crop without random augmentation.

The native state is represented by 14 values: end-effector position and axis-angle orientation, two gripper joint positions, and base position and axis-angle orientation. The 12-dimensional action preserves end-effector increments, gripper control, base/torso commands, and control mode. State and action use identity normalization. Four historical states and a 16-step action chunk are padded to $4\times60$ and $16\times60$, respectively. Loss masks exclude padded dimensions and unavailable future actions at trajectory tails. Thus, padding maintains a common model interface without introducing artificial supervision. Full-corpus validation checked all trajectories and frames, including action reordering and state alignment; all 96,129 video streams passed existence and frame-count checks, with full decoding additionally checked on seven trajectories.

\subsection{State and action interface}
\label[appendix]{sec:state_action_contract}
\Cref{tab:state_interface,tab:action_interface} specify the EE-first layout before padding, following the official XR1 client~\cite{xiaomi2026evalinterface} and RoboCasa adapter~\cite{robocasa2026vectorinterface}. Base-relative fields use the mobile-base center; world-relative fields use the simulator frame. Quaternion inputs in $(x,y,z,w)$ order are converted to rotation vectors $\theta\mathbf u$ in radians, not Euler angles.

\begin{table}[htbp]
\centering\small
\caption{Active 14-dimensional state before zero-padding to 60 dimensions. Index ranges are inclusive and zero-based. The Panda finger positions retain the native signed joint-coordinate order.}
\label{tab:state_interface}
\begin{tabularx}{\linewidth}{@{}L{1.35cm}L{4.1cm}Y@{}}
\toprule
Indices & Quantity / observation key & Units and reference \\
\midrule
0--2 & EEF site position; \path{end_effector_position_relative} & Metres; $(x,y,z)$ in the current base frame \\
3--5 & EEF body orientation; \path{end_effector_rotation_relative} & Radians; rotation vector relative to the current base frame \\
6--7 & Finger joint positions; \path{gripper_qpos} & Metres; the two Panda prismatic-joint coordinates in native order \\
8--10 & Base-center position; \path{base_position} & Metres; $(x,y,z)$ in the world frame \\
11--13 & Base orientation; \path{base_rotation} & Radians; rotation vector relative to the world frame \\
\bottomrule
\end{tabularx}
\end{table}

Upstream observations use the EEF site for position and the EEF body for legacy orientation. The two Panda finger joints are prismatic, so their position coordinates are lengths~\cite{robosuite2026mobileinterface}.

\begin{table}[htbp]
\centering\small
\caption{Active 12-dimensional policy action at the RoboCasa adapter boundary. Continuous entries use normalized controller units. Binary entries are thresholded at 0.5 by the wrapper.}
\label{tab:action_interface}
\begin{tabularx}{\linewidth}{@{}L{1.35cm}L{4.1cm}Y@{}}
\toprule
Indices & Quantity / action key & Units and reference \\
\midrule
0--2 & EEF translation command; \path{end_effector_position} & Dimensionless controller input; delta-position control in the base frame \\
3--5 & EEF rotation command; \path{end_effector_rotation} & Dimensionless controller input; delta-rotation control in the base frame \\
6 & Gripper close; \path{gripper_close} & Binary, unitless; below 0.5 maps to open, otherwise to close \\
7--8 & Planar base commands; first two entries of \path{base_motion} & Dimensionless velocity-control inputs along the current base-frame $x,y$ axes \\
9 & Base yaw command; third entry of \path{base_motion} & Dimensionless velocity-control input about the base $z$ axis \\
10 & Torso command; fourth entry of \path{base_motion} & Dimensionless input to the torso joint-position controller \\
11 & Hybrid mode; \path{control_mode} & Binary, unitless; below 0.5 maps to arm mode, otherwise to base mode \\
\bottomrule
\end{tabularx}
\end{table}

\Needspace{7\baselineskip}
Model preprocessing uses identity normalization, while continuous actions retain normalized controller units. The cited PandaOmron default uses base-frame delta OSC, base joint-velocity control, and torso joint-position control~\cite{robosuite2026mobileinterface}. Arm inputs in $[-1,1]$ scale to command limits of $\pm0.05$\,m and $\pm0.5$\,rad, not guaranteed observed displacements. Base translation is re-expressed internally from the current heading to the episode-initial reference. Metric direct-motion arguments use a separate tool interface.

State entries 14--59 are zero-padded, and action entries 12--59 are masked independently of trajectory-tail masking. The pinned sources specify the upstream interface and default controller semantics; historical-run configuration linkage retains the limits in \cref{app:repro}.

\subsection{Training objectives and optimization}
\label[appendix]{sec:sft_objective}

We fine-tune the executor with XR1's action-learning objectives under the native data contract. The training loss combines four terms:
\begin{equation}
 \mathcal L_{\mathrm{SFT}}
 =0.5\mathcal L_{\mathrm{flow}}
 +\mathcal L_{\mathrm{freq}}
 +0.5\mathcal L_{\mathrm{choice}}
 +0.5\mathcal L_{\mathrm{score}}.
 \label{eq:loss}
\end{equation}
Here $\mathcal L_{\mathrm{flow}}$ is the masked flow-matching mean-squared error. For action chunk $a$ and Gaussian noise $\epsilon$, the interpolated input is $(1-\tau)\epsilon+\tau a$, with target $a-\epsilon$ and $\tau=0.999(1-u)$, $u\sim\mathrm{Beta}(1.5,1.0)$. The flow branch uses four noise/time samples per training example. The frequency term compares temporal Fourier representations of the predicted and target flow on complete 16-step chunks; it excludes action dimensions 7--11 (zero-based), which encode base/torso and mode control. The choice loss supervises the best action candidate by masked $L_1$ error, and the score loss regresses the candidates' detached errors. All terms respect valid samples and supervision masks.

Input token embeddings are frozen, while the remaining trainable modules, including the vision-language backbone and action branch, are updated. Both runs use FusedAdam with $\beta=(0.9,0.95)$, $\epsilon=10^{-8}$, weight decay 0.1, and gradient-norm clipping at 1.0. The learning rate warms from $5\times10^{-7}$ to $3\times10^{-5}$ over 500 updates, then follows a cosine schedule to $5\times10^{-6}$. The schedule length matches each run's update budget. Training uses BF16 mixed precision, ZeRO Stage~2, gradient checkpointing, and seed 42.

The effective global batch is 512 valid frames. An exact-batch sampler assigns zero weight to extra physical slots when the device count does not divide 512, preserving the intended normalization across distributed workers. The one-epoch run comprises 56,848 full updates and one 50-frame update. The 120,000-update run contains two such epoch-tail updates and processes 61,439,076 valid frames, equivalent to 2.11086 corpus passes. Both runs start independently from the same pretrained model; the 120k run does not resume the one-epoch checkpoint.

\subsection{Training resources and inference exports}

Table~\ref{tab:training} summarizes the archived training configurations. The one-epoch run used 48 A800-SXM4-80GB devices and accumulated 111,491\,s between logged optimizer updates, approximately 30.97\,h. This interval includes waiting and checkpointing between updates. Its reported peak allocated GPU memory was 29.84\,GiB on the logging rank. The 120k run used 112 data-parallel workers; its configured five-epoch limit was superseded by the 120,000-update stopping criterion.

\begin{table}[htbp]
\centering\small
\caption{Archived SFT configurations. Both runs use the same pretrained initialization and Human300 corpus. Physical batch slots include zero-weight padding; effective batches count valid frames.}
\label{tab:training}
\begin{tabularx}{\linewidth}{@{}L{4.6cm}YY@{}}
\toprule
Item & One epoch & 120k updates \\
\midrule
Nodes $\times$ devices per node & $6\times8$ & $14\times8$ \\
Microbatch per device & 11 & 5 \\
Physical batch slots & 528 & 560 \\
Effective global batch & 512; final batch 50 & 512; two epoch-tail batches of 50 \\
Gradient accumulation & 1 & 1 \\
Optimizer updates & 56,849 & 120,000 \\
Valid frames processed & 29,106,226 & 61,439,076 \\
Equivalent corpus passes & 1.00000 & 2.11086 \\
Warmup / schedule length & 500 / 56,849 & 500 / 120,000 \\
Checkpoint interval & 2,500 updates; final state & 2,500 updates; final state \\
History / stride / chunk & 4 / 2 / 16 & 4 / 2 / 16 \\
\bottomrule
\end{tabularx}
\end{table}

Inference exports preserve the native data contract and the checkpoint's model parameters. Each export contains three safetensors shards; all 1,120 exported tensors were checked against the source model state. Resumable training additionally requires the original optimizer-state shards, which are not included in the inference package. Deployment uses eight NVIDIA L20 inference replicas with BF16 and FlashAttention~2, alongside RoboCasa simulation clients. The model-only policy executes 16 actions before replanning, using three $256\times256$ RGB views and the same state/history conventions as training.

\subsection{Archived Harness deployment}
The archived Harness run uses the one-epoch checkpoint, GPT-6 Astra, the target50 task list, the same environment seeds, the \texttt{pretrain} scene split, and native task horizons. It adds frozen same-task experience, depth/world information, native progress feedback, and direct motion tools, with a 400-call tool budget per episode. Physical actions from both XR1 and additional primitives count toward the native horizon. A planner tool call can request up to 40 XR1 chunks of 16 actions each.

The frozen experience library contains 111 payloads covering 43 of the 50 tasks, collected under a different VLA on seed~0. The recorded access summary reports reads before physical execution in all 2,150 episodes with available resources; the remaining 350 episodes have no task memory. Historical recipes guide decisions through text, while current observations ground physical action. Neither the library nor XR1 parameters are updated from test outcomes. This earlier deployment does not identify the effects of the later paging and working-memory implementation.

\subsection{Training completion and checkpoint assessment}
\label[appendix]{sec:training_convergence}
The one-epoch record decreases from a first logged total loss of 2.98681 to a final value of 0.16556. The 120k audit records 120,000 consecutive updates with finite loss metrics and zero skipped steps. These observations establish completion of the recorded numerical optimization runs. Policy quality is assessed by the rollout results in \cref{sec:archived_results}, with optimizer schedule and distributed configuration treated as part of each run.

These deployment results concern fixed-policy execution with frozen experience. Collecting Harness trajectories, curating them, and retraining XR1 remains a separate study whose development, collection, and final-evaluation records require independent identifiers and admission rules. \Cref{app:repro} links the archived record names. This archived SFT recipe is not a complete manifest for the separate Future-all series; available run identities and fields are stated in \cref{sec:future_results,app:baseline_provenance}.

\clearpage
\section{Evaluation registry and accounting details}
\label[appendix]{app:evaluation_audit}

\subsection{Study registry and evidence status}
\begin{table}[htbp]
\centering\small
\caption{Configuration and evidence registry. A described implementation or evaluation plan does not imply a measured performance gain.}
\label{tab:study_registry}
\begin{tabularx}{\linewidth}{@{}L{2.65cm}Y L{3.3cm}@{}}
\toprule
Study & Configuration & Available evidence \\
\midrule
Archived policy study & Released adapted model; one-epoch and 120k XR1 SFT checkpoints; policy-only execution & 2,500 selected outcomes per checkpoint \\
Archived Harness & GPT-6 Astra; fixed one-epoch XR1; frozen same-task experience; enhanced observations and motion tools & 2,500 paired outcomes, audited actions, and SDK usage records \\
Modular memory & \texttt{none}, \texttt{frozen}, \texttt{working}, and \texttt{hybrid}; separate episode-state lifecycle & Implementation specified; controlled task results not reported \\
Custom RSI & \texttt{gpt-6.1-sol}, high reasoning; 170 development cells per round; two candidate rounds & 850 final cells per prompt specified; final scores and complete matrix not reported \\
Future-all policy study & XR1 SFT with/without teacher-feature supervision at existing visual tokens; training-only predictor & 2,500 policy-only episodes per model and condition \\
\bottomrule
\end{tabularx}
\end{table}

The register distinguishes measured outcomes from implemented memory and RSI configurations without reported task gains. Development catalogs and reference comparisons appear in \cref{app:rsi_protocol,sec:controlled_studies}. Task-set membership and scene split remain distinct. The current \texttt{ld} implementation separates planning, memory recovery, episode state, and offline RSI; its historical full-task-read profile is documented in \cref{sec:historical_memory_profile}.

\subsection{Attempt records and adjudication}
\label[appendix]{app:attempt_audit}
Each attempt record links the planned task/seed cell, attempt order, configuration, native outcome, error category, termination reason, elapsed time, and physical/tool cost. The definitions in \cref{eq:metric,eq:first_attempt} distinguish selected-valid success from first-attempt reliability. Planner reasoning failures and invalid tool choices remain part of reliability accounting; scored failures, errors, and infrastructure-invalid attempts have separate statuses.

The counts in \cref{sec:attempt_accounting} apply the recorded adjudication of \path{17-TurnOnSinkFaucet-e44}. Its first complete failure is retained rather than replaced by a later result. The 19 unaccepted first attempts have heterogeneous raw statuses and must not all be relabelled as infrastructure faults.

All 2,500 selected tool ledgers were checked, with no coordinator/native-score disagreement. Renderer guards recorded no failures across 8,161,836 checked pixel reads, establishing guard coverage rather than cross-machine pixel equality. The SDK counter records 21 tool calls versus the native ledger's 20 in the adjudicated faucet episode; executed-tool statistics use the native count. The limits of baseline first-attempt and discarded-attempt cost accounting are stated in \cref{sec:attempt_accounting}.

\subsection{Usage and case-record scope}
\label[appendix]{app:usage_scope}
Historical SDK usage and elapsed-time fields are available for all 2,500 selected episodes in the archived \path{cases/*/latest.json} records. These records must not be conflated with usage gaps in later CLI-based runs. The totals in \cref{tab:planner_cost} accumulate selected-episode usage, including repeated input context. They do not cover discarded attempts or service setup; cached input is a subset of total input. Complete planner-loop time includes model/network waiting and tool execution.

Stage-completion and recovery-conditioned metrics require a fixed decomposition and an explicit intervention-detection rule; they are not reported here. Likewise, a later rerun with the same seed cannot establish the unrecorded state of an old episode. The raw case identifiers, audit sources, and remaining release requirements are listed in \cref{app:repro}.

\clearpage
\section{Reference stage and cognitive-map views}
\label[appendix]{app:reference_views}
\label[appendix]{sec:cognitive_view}
In this paper a cognitive map is a reference view over task-relevant entities, relationships, progress, and available context. Its implemented carriers are feedback messages, observed conditions, and planner notes. Metacognitive coordination is the feedback-dependent choice among observation, learned-skill execution, direct motion, and note revision. The definitions below make these roles explicit; they do not posit a separate learned graph extractor or a calibrated metacognitive policy.
A reference stage plan organizes dependencies as $\mathcal P=(\mathcal U,\mathcal E_P)$. Each stage contains
\begin{equation}
 u_i=(g_i,\mathrm{pre}_i,\mathrm{post}_i,\mathrm{verify}_i,\mathcal R_i),
 \label{eq:stage}
\end{equation}
namely a subgoal, preconditions, expected postconditions, an evidence rule, and admissible recovery options. For this reference view, verification can be complete, incomplete, or unknown. Missing evidence cannot certify a stage. A later action that invalidates a supporting condition requires that dependency to be checked again. Evaluation stages are specified independently of the planner's decomposition.

At tool boundary $k$, a reference cognitive-map view is
\begin{equation}
 \mathcal C_k=(\mathcal V_k,\mathcal E^{\mathrm{rel}}_k,\mathbf p_k,W_k),
 \label{eq:cogmap}
\end{equation}
where $\mathcal V_k$ indexes task-relevant entities, $\mathcal E^{\mathrm{rel}}_k$ their relations, $\mathbf p_k$ progress evidence, and $W_k$ available working context. The superscript distinguishes reference relations from the implemented working-state tuple $\mathcal E_k$. \Cref{tab:context_mapping} identifies the actual carriers and the parts that remain reference annotations.

\begin{table}[htbp]
\centering\small
\caption{Reference task views and their runtime carriers. The formulation does not assume a separately constructed or learned graph.}
\label{tab:context_mapping}
\begin{tabularx}{\linewidth}{@{}L{2.7cm}Y Y@{}}
\toprule
Reference quantity & Runtime carrier & Interpretation \\
\midrule
Progress $\mathbf p_k$ & Current observed conditions $P_k$ and recent events $R_k$ & Inspectable evidence, with missing conditions retained as unknown \\
Working context $W_k$ & Available messages $\mathcal H_k$, including disclosed pages and working snapshots; fixed prompt $\mathcal L_{\mathrm{ctx}}$ & Context actually supplied to the planner, with source and validity distinctions \\
Entities and relations $\mathcal V_k,\mathcal E^{\mathrm{rel}}_k$ & Mentions in tool feedback and planner text, when present & A reference indexing view; no separate object-tracking or relation-graph extractor is assumed \\
Stages $\mathcal P,u_i$ & Task instruction, planning text, and available completion evidence & Optional dependency annotations; the current tool loop does not require a materialized stage graph \\
\bottomrule
\end{tabularx}
\end{table}

As an illustrative information flow, consider transporting a mug after consulting a historical page. Reading that page records disclosure in $\mathcal D_k$ and provides advice through a returned message. A planner-created location note remains a hypothesis. Navigation advances physical time and triggers the documented invalidation of geometric notes. New feedback then determines which conditions are observed; an absent holding predicate remains unknown. The planner can request another observation before continuing. This example explains the information contract rather than reporting an evaluated trajectory.

\end{document}